\ifdefined\pdfminorversion\pdfminorversion=7\relax\fi
\RequirePackage{fix-cm}
\PassOptionsToPackage{capitalize}{cleveref}
\documentclass[11pt,letterpaper]{tea}
\usepackage{mathtools}
\usepackage{algorithm}
\usepackage{algorithmic}
\usepackage{adjustbox}
\usepackage{needspace}
\usepackage{etoolbox}

\BeforeBeginEnvironment{tabular}{\adjustbox{max width=\linewidth}\bgroup}
\AfterEndEnvironment{tabular}{\egroup}
\titlespacing*{\section}{0pt}{13pt}{5pt}
\titlespacing*{\subsection}{0pt}{10pt}{4pt}
\titlespacing*{\paragraph}{0pt}{6pt}{.6em}
\newcommand{\ci}[2]{\,{\scriptsize[#1,\,#2]}}
\newcommand{\ours}{\textbf{LeapStep}}

\colorlet{LeapTint}{accent2!16!white}
\colorlet{LeapInk}{accent}
\newcommand{\leapname}{\textcolor{LeapInk}{\textbf{LeapStep}}}
\makeatletter
\newcommand{\leapband}{\rlap{\color{LeapTint}%
  \rule[-\dp\@arstrutbox]{\linewidth}{\dimexpr\ht\@arstrutbox+\dp\@arstrutbox\relax}}}
\makeatother

\renewcommand{\mymaketitle}{%
  \vspace*{-1.15cm}%
  \noindent
  \includegraphics[height=1.0cm]{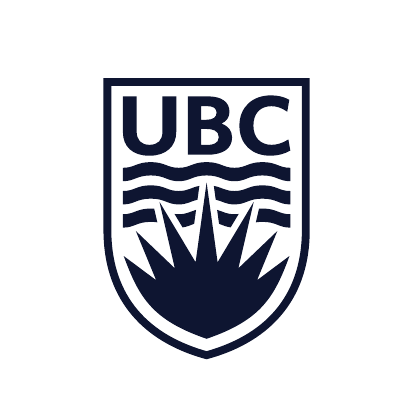}%
  \hspace{0.25cm}%
  \includegraphics[height=0.9cm]{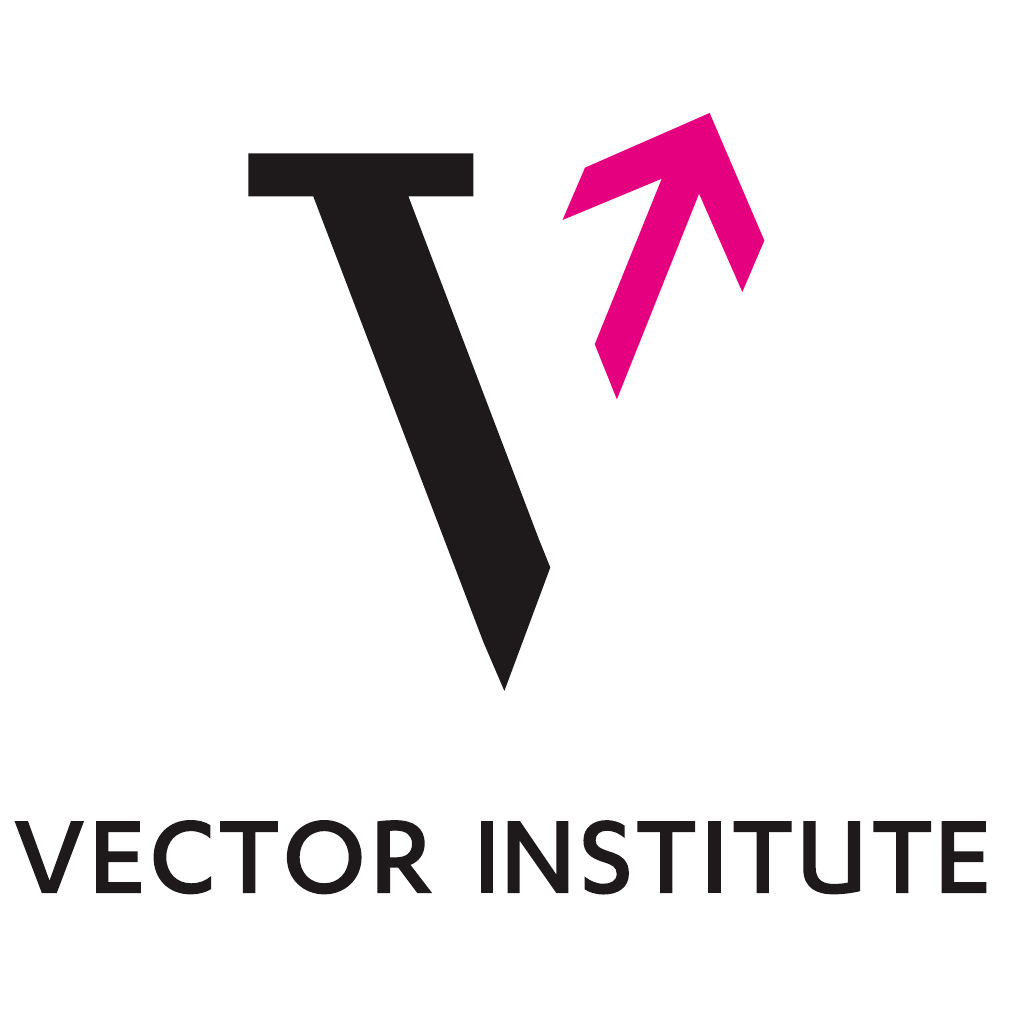}%
  \hspace{0.2cm}%
  \includegraphics[height=0.85cm]{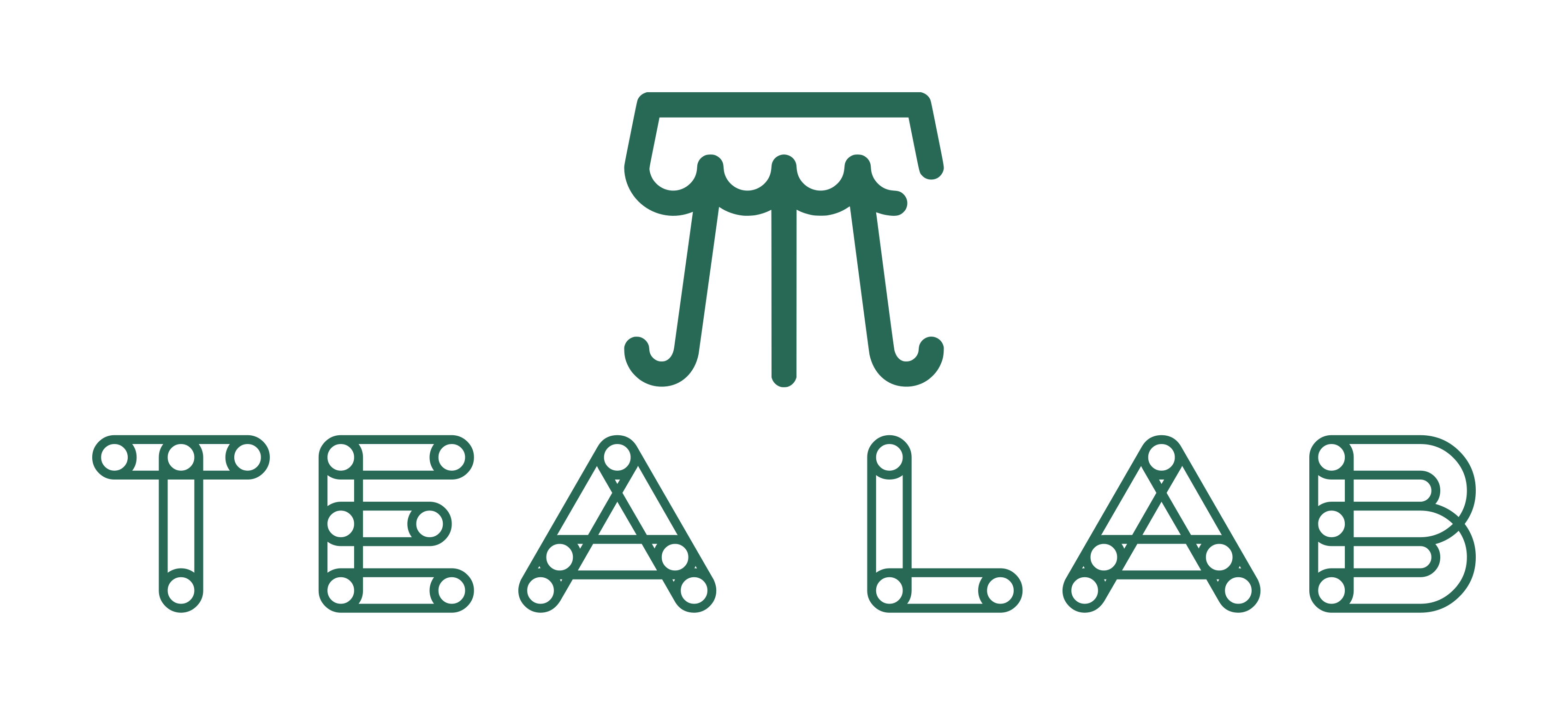}\par
  \vspace{0.25cm}%
  \begin{tcolorbox}[enhanced,frame hidden,colback=bg,arc=8pt,
    left=0.55cm,right=0.55cm,top=0.58cm,bottom=0.58cm,before skip=0pt,after skip=0pt]
    {\raggedright\small\sffamily\bfseries\color{accent}R\kern.09em E\kern.09em S\kern.09em E\kern.09em A\kern.09em R\kern.09em C\kern.09em H\enspace B\kern.09em L\kern.09em O\kern.09em G\par}
    \vspace{4pt}
    {\raggedright\setstretch{1.21}\nohyphens{\titlelist}\par}
    \vspace{4pt}
    {\raggedright\setlength{\parskip}{0pt}%
      {\color{accent}\nohyphens{\authorlist}\par}
      \vspace{2pt}
      {\small\affiliationlist\hfill\textsuperscript{*}Corresponding author\par}}
    \vspace{6pt}
    {\abstractlist\par}
  \end{tcolorbox}%
}
\title{LeapStep: Learning to Reduce Recurrent Computation in Looped Transformers}
\author[1,2]{Xuanqi Zhang}
\author[1,2]{Yushu Li}
\author[1,2]{Jiaqi Liu}
\author[1,2,*]{Xiaoxiao Li}
\affiliation[1]{University of British Columbia}
\affiliation[2]{Vector Institute}
\hypersetup{pdftitle={LeapStep: Learning to Reduce Recurrent Computation in Looped Transformers},
  pdfauthor={Xuanqi Zhang, Yushu Li, Jiaqi Liu, Xiaoxiao Li},bookmarksdepth=2}
\abstract{
\large\setlength{\parskip}{6pt}\setstretch{1.14}%
\textbf{TL;DR}\quad How much of a looped Transformer's computation can be predicted and avoided?
We find that a single hidden-state update can anticipate how the trajectory will turn, yet more accurate predictions can sometimes make inference slower.

Guided by these findings, we introduce \ours{}, which learns linear corrections from the model's own trajectories without labels or backpropagation.

On Huginn, \ours{} reduces decoding depth by \textbf{33.9\%} at comparable accuracy and achieves up to \textbf{$\mathbf{3.5}\times$ end-to-end speedup} against fixed 32-pass decoding.
}

\begin{document}
\maketitle

\begin{figure}[!b]
  \centering
  \includegraphics[width=.95\textwidth]{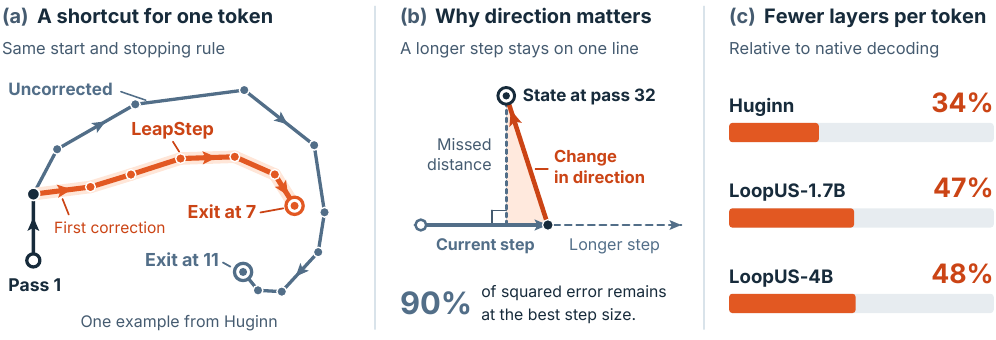}
  \caption{{With the goal of fitting the final state of pass 32,} \textbf{LeapStep learns how far to move and in which direction.}
  (a)~Both paths trace one held-out Huginn token in the same two-dimensional projection. LeapStep exits four passes earlier.
  (b)~The vertical gap shows the error left after choosing the best step size for each token. On Huginn, we predict the state at pass 32 from pass 2.
  (c)~Bars show the reduction in layers per token across 5,078 math problems. The Huginn bar uses native early exit as the baseline. Against fixed 32-pass decoding, \ours{} achieves a $3.5\times$ end-to-end speedup at batch size 16.}
  \label{fig:teaser}
\end{figure}

\begingroup
\setstretch{1.03}
\setlength{\parskip}{3.7pt plus .5pt}
\setlength{\smallskipamount}{1pt}
\section{Introduction}\label{sec:intro}
Looped Transformers adapt the amount of computation spent on each token by repeatedly applying a shared block to refine its representation \citep{geiping2025huginn,mcleish2025retrofit,zhu2025ouro,park2026loopus}. This flexibility comes at a cost. Each pass depends on the output of the preceding pass, and reaching full model quality typically requires deep recurrence—32 passes by default in Huginn, a 3.5B-parameter recurrent language model. Inference acceleration therefore aims to match this full-depth state in far fewer steps. Yet even with early exit, Huginn still averages nearly eleven sequential passes through its four-layer block per generated token.

\Needspace{4\baselineskip}
Existing inference methods intervene at different points in this computation. FlyingStart predicts the initial state (a warm start) from the current token and the preceding token's exit state \citep{li2026flyingstart}. Early exit stops the recurrence when further updates become small. Between the warm start and early exit, step-size controllers rescale each update \citep{taps2026,guo2026rightdirection,movahedi2026fprm}. Their effectiveness depends on whether later updates follow the direction of the current one.

A predicted state can support immediate decoding or one final pass \citep{zhao2026oneloop}. What happens if we repeatedly feed predictions back into the loop (\cref{fig:teaser}a)? We fit two linear predictors of the displacement to pass 32. State uses the current block output. Residual uses the change in hidden state during that pass, which we call the \emph{residual}.

Both predictors bring Huginn closer to the target, yet State delays exit and Residual accelerates it (\cref{fig:prediction-depth}a).
Why? A correction can shorten the distance to the target while making the next update larger, and Huginn uses the size of that update to decide when to exit. We ask three questions.

\smallskip
\noindent\textbf{RQ1.} \emph{Can a single update predict how the trajectory will turn?}

\smallskip
\noindent\textbf{RQ2.} \emph{How does the direction of prediction error affect how quickly the model exits?}

\smallskip
\noindent\textbf{RQ3.} \emph{How can we use the frozen model's own trajectories to learn corrections that accelerate decoding?}
\smallskip

\noindent\textbf{Contributions.}
(i) Across eight looped models, a linear map of the first residual explains 23--83\% of the variance in the next update. On Huginn, most of the prediction gain comes from motion beyond the reach of scalar extrapolation.

\noindent (ii) For affine recurrent blocks, we show how prediction errors of equal magnitude can shrink or amplify the next update depending on their direction.

\noindent (iii) We introduce \ours{}, which maps early residuals to corrections and refits each map on corrected trajectories in closed form, without labels or backpropagation.

\noindent (iv) We evaluate eight benchmarks. On Huginn, \ours{} with a refitted warm start uses 33.9\% fewer layers than native early exit at comparable accuracy and achieves $3.5\times$ speedup over fixed 32-pass decoding at batch size 16. At roughly 32 layers per token, it leads TAPS by 2.84 accuracy points and Broyden by 1.65. On LoopUS, a single correction replaces the second pass.
\endgroup

\setlength{\parskip}{3pt plus .5pt}
\setlength{\intextsep}{7pt}
\setlength{\abovedisplayskip}{6pt}
\setlength{\belowdisplayskip}{6pt}
\setlength{\abovedisplayshortskip}{3pt}
\setlength{\belowdisplayshortskip}{4pt}
\titlespacing*{\subsection}{0pt}{8pt}{4pt}
\captionsetup{font=footnotesize,skip=4pt}
\section{Problem Formulation}\label{sec:problem}
\subsection{Recurrent computation}\label{sec:background}
Given a prefix $x$, a looped Transformer starts from an initial state $h_0$ and runs a shared block for at most $K$ passes.
At pass $k$, the block takes $h_{k-1}$ as input and produces the raw output $f_k$.
We call the change made by the block its \emph{residual},
\begin{equation}
 f_k=F_k(h_{k-1}),\qquad r_k=f_k-h_{k-1}.
 \label{eq:native}
\end{equation}
We write $h_k$ for the state passed to the next iteration or, at exit, to the readout.
In the original model, $h_k=f_k$.
When we correct the block's output, $f_k$ still denotes the raw output and $h_k$ includes the correction.

Huginn keeps the prefix fixed (\cref{app:pred-protocol}). With threshold $\varepsilon$ and $K=32$, it exits at
\begin{equation}
 \tau=\min\{1\le k\le K:\ \|r_k\|_2\leq\varepsilon\|f_k\|_2\ \text{or}\ k=K\}.
 \label{eq:exit}
\end{equation}

\subsection{Accelerating recurrent computation}\label{sec:acceleration}
To anticipate what later passes will add, we apply a lightweight correction $g_k$ to the block output,
\begin{equation}
 \underbrace{\qquad h_k\qquad}_{\text{Updated state}}
 =
 \underbrace{\qquad f_k\qquad}_{\text{Block output}}
 +
 \underbrace{\;g_k(h_{k-1},f_k)\;}_{\text{Correction}}.
 \label{eq:correction}
\end{equation}
Huginn checks the exit condition in \eqref{eq:exit} using $r_k$ and $f_k$ before applying the correction.
It then uses $h_k$ for the next pass or for readout.

Let $\tau_{g,\varepsilon}(x)$ be the exit pass and $y_{g,\varepsilon}(x)$ the greedy next token. Full-depth decoding on the same prefix gives $y_K(x)$ after $K$ uncorrected passes. Our goal is to minimize layers per token at a given level of next-token agreement,
\begin{equation}
 \min_{g,\varepsilon}\ \mathbb{E}_x[L(\tau_{g,\varepsilon}(x))]
 \quad\text{s.t.}\quad
 \Pr_x[y_{g,\varepsilon}(x)=y_K(x)]\geq 1-\delta .
 \label{eq:objective}
\end{equation}
On Huginn, $L(\tau)=4+4\tau$ and $\delta$ sets the allowed disagreement rate. We use \eqref{eq:objective} to compare decoders. 
\paragraph{Calibration and inference.}
We learn $g_k$ offline and keep it fixed at inference. On calibration
prefixes $\mathcal{D}_{\mathrm{cal}}$, we run the model to pass $K$ and
record the residual $r_k$ and the remaining displacement $h_K - f_k$.
Since directly minimizing (4) is difficult, we fit $g_k$ to a surrogate,
\begin{equation}
\min_{g_k}\; \sum_{x \in \mathcal{D}_{\mathrm{cal}}}
\bigl\| g_k(h_{k-1}, f_k) - (h_K - f_k) \bigr\|_2^2 + \Omega(g_k),
\end{equation}
where $\Omega$ is a ridge penalty. We select the penalty and the threshold
$\varepsilon$ on held-out questions, and report results on disjoint test
questions. At inference, each correction uses only $h_{k-1}$ and $f_k$, requiring no additional full-depth reference trajectory.

\section{A single update can predict how the trajectory will turn}\label{sec:dynamics}
\subsection{Predicting the remaining displacement}\label{sec:predictability}
On an uncorrected trajectory, the remaining displacement over $m$ passes is
\begin{equation}
  \Delta_{k,m}=h_{k+m}-f_k=\sum\nolimits_{j=1}^{m}r_{k+j}.
  \label{eq:future-sum}
\end{equation}
\begin{figure}[!b]
\centering
\begin{minipage}[c]{.50\linewidth}
\includegraphics[width=\linewidth]{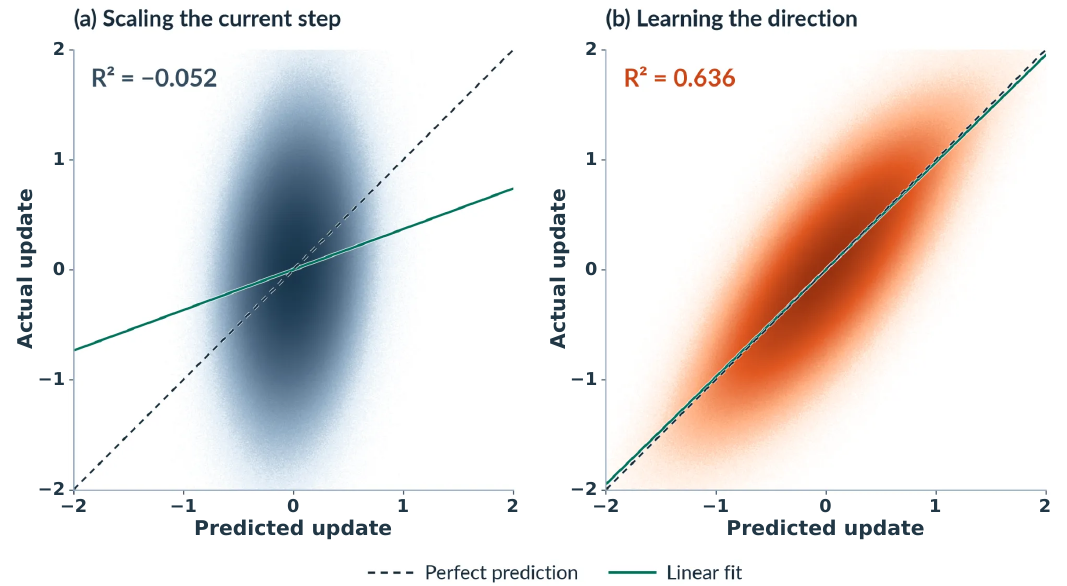}
\end{minipage}\hfill
\begin{minipage}[c]{.46\linewidth}
\captionsetup{justification=raggedright,singlelinecheck=false}
\caption{\textbf{Predicting the second update on Huginn.} Dashed lines show perfect prediction and solid lines the linear fit. $R^2$ uses the calibration mean. See \cref{sec:local} for local derivatives.}
\label{fig:first-update}
\end{minipage}
\end{figure}

We fit a linear map from $r_k$ to $\Delta_{k,m}$ for each $(k,m)$. On held-out questions across eight models, a linear map of $r_1$ explains \textbf{23--83\%} of the variance in $r_2$, from Ouro-1.4B to LoopUS-1.7B (\cref{tab:pred-full}).

On Huginn, rescaling $r_1$ does worse than predicting the calibration mean. A matrix can use one coordinate to predict another, explaining nearly two thirds of the variance in $r_2$ (\cref{fig:first-update}).

With a warm start, a linear map of $r_1$ also explains 43\% of the variance in $h_{32}-f_1$. The better of the scalar and diagonal fits explains only 5\%. What explains this gap?

\Needspace{7\baselineskip}
\subsection{How much of the turn can a single update predict?}\label{sec:turn}
At pass two on Huginn, a scalar step can move only along $f_2+\alpha r_2$ (\cref{fig:teaser}b). Split $\Delta_{2,30}$ into components parallel and perpendicular to $r_2$. Even with access to $h_{32}$, the best step leaves squared error $\min_\alpha\|h_{32}-(f_2+\alpha r_2)\|_2^2=\|\Delta_\perp\|_2^2$.

Across tokens, \textbf{90\% of the remaining squared displacement} lies perpendicular to the second update. The best step size removes 10\% of the squared error. A linear map removes 45\%, including 36 percentage points from the perpendicular component (\cref{fig:app-directions}). Does predicting this turn help the model exit sooner?

\setlength{\intextsep}{7pt}
\captionsetup{font=footnotesize,skip=4pt}
\begingroup
\setlength{\parskip}{4pt}
\titlespacing*{\subsection}{0pt}{8pt}{4pt}
\section{The direction of prediction error affects early exit}\label{sec:savings}

Suppose we could predict where a trajectory will end after 32 passes.
Could we simply decode from that prediction and skip the remaining computation?

\subsection{Why continue computation after a prediction?}\label{sec:jump}

We try a shorter jump first. After four passes on Huginn, we predict the state at pass eight and decode from it.
This closes only about 10\% of the gap in next-token agreement between passes four and eight (\cref{fig:app-jumps}a).
Even a small error can change which token ranks first.

What if we give Huginn a chance to revise the prediction?
We feed the predicted state back into the block and let it run until early exit.
Each new update also gives us another chance to predict ahead.

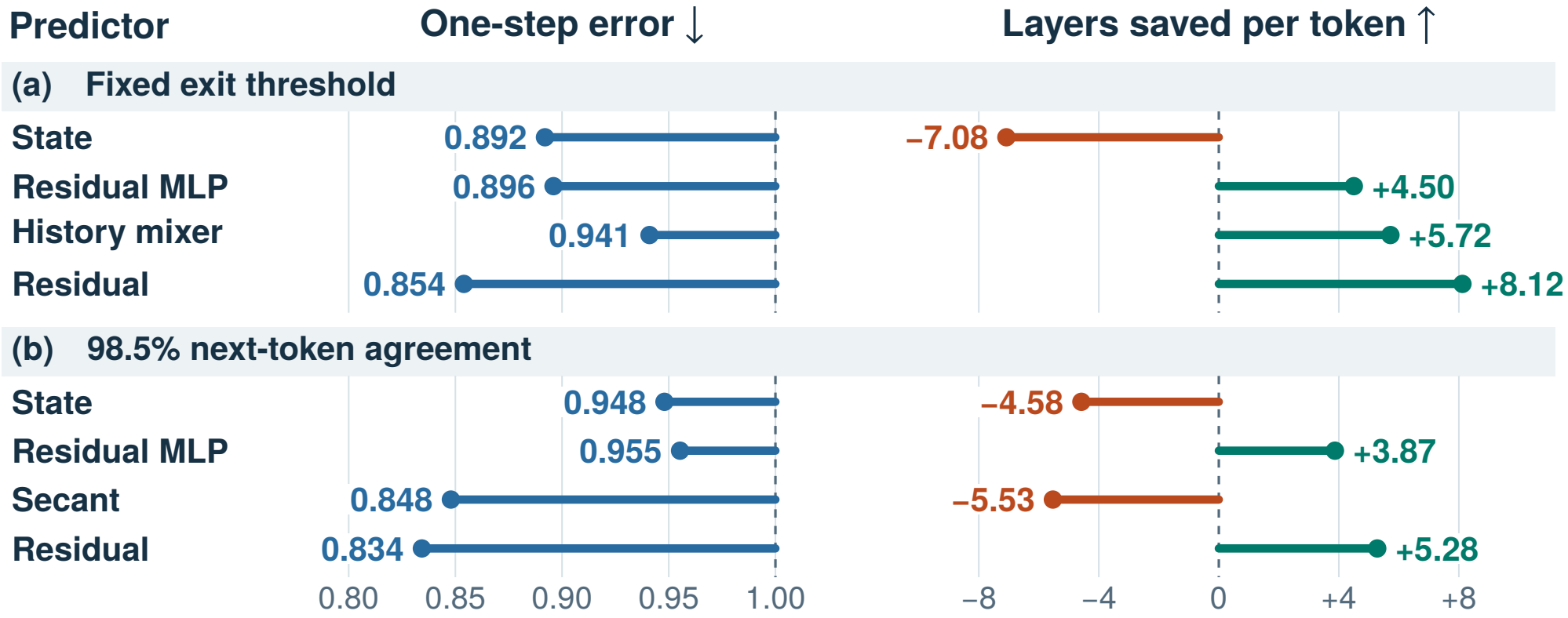
\begin{figure}[!b]
\centering
\begingroup
\definecolor{pdInk}{HTML}{163044}
\definecolor{pdBlue}{HTML}{286BA0}
\definecolor{pdTeal}{HTML}{007A6A}
\definecolor{pdRust}{HTML}{BB491E}
\definecolor{pdSlate}{HTML}{536A7C}
\definecolor{pdRule}{HTML}{D6E1E7}
\begin{tikzpicture}[
  x=.00170\linewidth,y=-.69pt,
  every node/.style={inner sep=0pt,outer sep=0pt,text=pdInk,
    font=\sffamily\bfseries\fontsize{9}{10}\selectfont},
  heading/.style={font=\sffamily\bfseries\fontsize{10}{11}\selectfont},
  tick/.style={font=\sffamily\fontsize{8.5}{9.5}\selectfont,text=pdSlate},
  stem/.style={line width=2pt,line cap=round}
]
  \path[use as bounding box] (0,0) rectangle (466,211);
  \node[heading,anchor=west] at (2,7) {Predictor};
  \node[heading] at (168,7) {One-step error $\downarrow$};
  \node[heading] at (365,7) {Layers saved per token $\uparrow$};
  \foreach \y/\panel/\setting in {
    20/a/Fixed exit threshold,
    112/b/98.5\% next-token agreement}{
    \fill[pdRule!44] (0,\y) rectangle (466,\y+17);
    \node[anchor=west] at (3,\y+8.5) {(\panel)\quad\setting};
    \foreach \x in {104,136,168,200,232,293,329,401,437}
      \draw[pdRule,line width=.38pt] (\x,\y+17) -- (\x,\y+87);
    \foreach \x in {232,365}
      \draw[pdSlate,line width=.60pt,dash pattern=on 2pt off 2pt] (\x,\y+17) -- (\x,\y+87);
  }
  \foreach \x/\v in {104/0.80,136/0.85,168/0.90,200/0.95,232/1.00,
                         293/\textminus8,329/\textminus4,365/0,401/+4,437/+8}
    \node[tick] at (\x,206) {\v};
  \foreach \y/\method/\err/\saving in {
     46/State/0.892/-7.08,
     63/Residual MLP/0.896/4.50,
     80/History mixer/0.941/5.72,
     97/Residual/0.854/8.12,
    138/State/0.9480/-4.58,
    155/Residual MLP/0.9553/3.87,
    172/Secant/0.8479/-5.53,
    189/Residual/0.8343/5.28}{
    \pgfmathsetmacro{\xerr}{232+640*(\err-1)}
    \pgfmathsetmacro{\xsave}{365+9*\saving}
    \node[anchor=west] at (3,\y) {\method};
    \draw[stem,pdBlue] (232,\y) -- (\xerr,\y);
    \fill[pdBlue] (\xerr,\y) circle[radius=2.2pt];
    \node[anchor=east,text=pdBlue,fill=white,inner sep=.7pt] at (\xerr-4.5,\y)
      {\pgfmathprintnumber[fixed,fixed zerofill,precision=3,assume math mode=true]{\err}};
    \ifdim\saving pt>0pt
      \colorlet{pdGain}{pdTeal}
      \node[anchor=west,text=pdGain,fill=white,inner sep=.7pt] at (\xsave+4.5,\y) {+\saving};
    \else
      \colorlet{pdGain}{pdRust}
      \pgfmathsetmacro{\cost}{abs(\saving)}
      \node[anchor=east,text=pdGain,fill=white,inner sep=.7pt] at (\xsave-4.5,\y)
        {\textminus\pgfmathprintnumber[fixed,fixed zerofill,precision=2,assume math mode=true]{\cost}};
    \fi
    \draw[stem,pdGain] (365,\y) -- (\xsave,\y);
    \fill[pdGain] (\xsave,\y) circle[radius=2.2pt];
  }
\end{tikzpicture}
\endgroup
\captionsetup{skip=2pt}
\caption{\textbf{Similar errors can have opposite effects on early exit.}
Dashed lines mark FlyingStart on Huginn. Error is the fraction of the distance to pass 32 left after one correction.
(a) Original warm start, fixed threshold of 0.085 (\cref{tab:solver-controls}).
(b) Refitted warm start, matched agreement with 32-pass decoding (\cref{app:predictor-sweep}).}
\label{fig:prediction-depth}
\end{figure}

\subsection{Similar prediction errors can lead to different exit times}\label{sec:representation}

Two rank-256 maps predict the displacement to pass 32. State uses the block output $f_k$ and Residual uses the update $r_k$.
Both reduce one-step error. At a fixed exit threshold, State adds 7.08 layers per token and Residual saves 8.12 over FlyingStart, a gap of \textbf{15.20 layers per token} (\cref{fig:prediction-depth}a).

\Needspace{6\baselineskip}
\noindent\textbf{Why does the residual help?}
As Huginn approaches a fixed point, $r_k$ approaches zero. So does the correction $C_k r_k$.
Could that alone explain why Residual helps?

We test this idea with \emph{Secant}. Like Residual, it applies a matrix to $r_k$.
Secant learns from pairs of consecutive updates, while Residual learns to predict the remaining displacement (\cref{app:predictor-sweep}).
Their one-step errors differ by just 0.0136. Yet at 98.5\% next-token agreement with 32-pass decoding, Residual saves 5.28 layers per token and Secant adds 5.53, a gap of \textbf{10.81 layers per token} (\cref{fig:prediction-depth}b).

Both corrections vanish at fixed points. Why does one let Huginn exit so much sooner?

\subsection{How prediction errors propagate through recurrent computation}\label{sec:horizon-theory}\label{sec:fit}

Huginn checks the size of the update relative to the block output \emph{before} applying a correction (\cref{eq:exit}).
The first exit decision a correction can change comes one pass later.
What happens to the error during that pass?

\noindent\textbf{A two-dimensional example.}
Consider a block $F(h)=Jh+b$ with $J=\mathrm{diag}(0.9,-0.9)$.
Imagine two predictions that miss the target by one unit, one along each axis.
After one pass, the first error shrinks from $1$ to $0.9$, a change of $0.1$.
The second crosses to the other side, from $1$ to $-0.9$, a change of $1.9$.
The two errors have the same size, yet the second changes the next residual \textbf{19 times} as much as the first.

\noindent\textbf{How direction enters the next update.}
For any affine block $F(h)=Jh+b$, the next $m$ uncorrected updates are $Jr_k,\ldots,J^m r_k$.
Their sum gives the remaining displacement,
\begin{equation}
    \Delta_{k,m}=P_m r_k,
    \qquad
    P_m=\sum_{j=1}^{m}J^j.\label{eq:finite}
\end{equation}
Suppose the learned map $C_k$ misses this displacement by $e_k=C_k r_k-P_m r_k$.
The corrected state is $h_k=f_k+P_m r_k+e_k$.
Applying the block once more gives
\begin{equation}
    r_{k+1}
    =
    \underbrace{J^{m+1}r_k}_{\text{Residual after exact prediction}}
    -
    \underbrace{(I-J)e_k}_{\text{Effect of prediction error}}.\label{eq:feedback}
\end{equation}
Depending on its direction, $-(I-J)e_k$ can reinforce the residual after an exact prediction or cancel part of it.
Even when two predictions are equally close to their target, the next update can fall below the exit threshold for one and exceed it for the other.

\noindent\textbf{Proposition (repeated corrections).}
Write $e_k=E_k r_k$ and $M_k=J^{m+1}-(I-J)E_k$.
If $\|M_j\|\le q<1$ in a common induced norm over $n$ consecutive corrected passes, then $\|r_{k+n}\|\le q^n\|r_k\|$ (\cref{app:corrected}).

A single prediction tells us how much closer we get to the target.
To see how many passes we can skip, we need to follow the trajectory that comes after it.
\endgroup

\Needspace{10\baselineskip}
\section{LeapStep learns corrections from the frozen model's own trajectories}\label{sec:leapstep}
To predict how the trajectory will turn, \ours{} uses a matrix $C_k$ that can capture the component of the remaining displacement perpendicular to the current update (\cref{sec:dynamics}). The direction of prediction error affects early exit (\cref{sec:savings}). On Huginn, repeated residual corrections accelerate exit while state corrections delay it. We therefore set $g_k(h_{k-1},f_k)=C_k r_k$ in \eqref{eq:correction}. At each early pass, \ours{} adds the predicted remaining displacement to the hidden state,
\begin{equation}
 h_k=f_k+C_k r_k=h_{k-1}+(I+C_k)r_k .
 \label{eq:leap}
\end{equation}

\setlength{\abovedisplayskip}{6pt}
\setlength{\belowdisplayskip}{6pt}
\setlength{\parskip}{3pt plus .5pt}
\begin{figure}[!t]
  \captionsetup{font=footnotesize}
  \centering
\includegraphics[width=.86\textwidth]{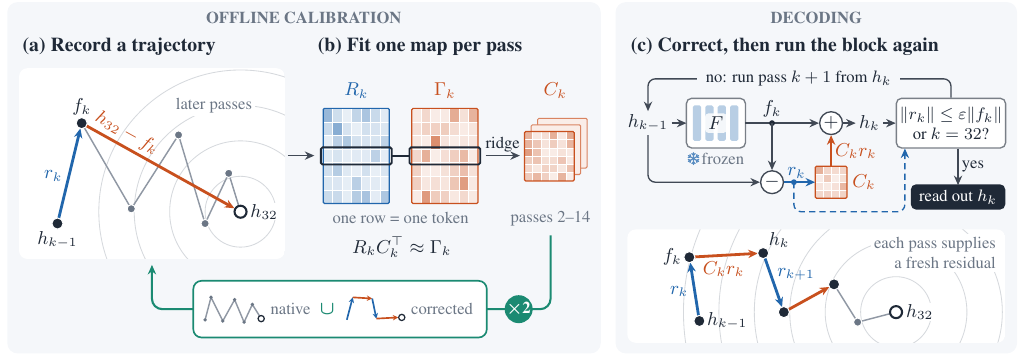}
  \caption{\textbf{How \ours{} learns and applies a correction.} (a) Record the residual (blue) and remaining displacement (orange). (b) Fit one matrix per pass and refit on corrected trajectories. (c) The next pass starts from the corrected state.}
\label{fig:leapstep}
\end{figure}

\Needspace{9\baselineskip}
\subsection{Fitting one matrix per pass}\label{sec:ridge-fit}
The remaining displacement depends on how many passes remain (\cref{sec:horizon-theory}), so we fit one matrix per early pass. We run the frozen model to pass $K$ (32 on Huginn, two on LoopUS). Each sampled token contributes a residual $r_k$ and a target $h_K-f_k$ as rows of $R_k$ and $\Gamma_k$ (\cref{fig:leapstep}a). Ridge regression gives
\begin{equation}
 \widetilde C_k=\Gamma_k^\top R_k
 (R_k^\top R_k+\lambda_k\bar\sigma_k I)^{-1}.
 \label{eq:ridge-sol}
\end{equation}
Here $\bar\sigma_k=\operatorname{tr}(R_k^\top R_k)/d$ for hidden width $d$. We select $\lambda_k$ on held-out data. The model supplies its own targets, so this closed-form fit requires no labels or backpropagation.

\subsection{Refitting on corrected trajectories}\label{sec:refine}

Each correction changes the trajectory on which subsequent predictions are made.
For example, starting pass three from $f_2 + C_2 r_2$ changes both the residual $r_3$ and its prediction target $h_K - f_3$.
Consequently, maps fitted on the frozen model's original trajectories may encounter different inputs during decoding.

To account for this distribution shift, we iteratively collect trajectories under the current corrections, pool them with all previously collected trajectories, and solve \eqref{eq:ridge-sol} again \citep{ross2011dagger}.
Each target uses the endpoint of its own trajectory (\cref{app:refit-theory}).
On Huginn, we also refit the warm start once on corrected trajectories and hold it fixed during subsequent rounds of refitting.

\noindent\textbf{Decoding.}\label{sec:deploy}
At inference time, \ours{} applies one matrix-vector product per executed pass from 2 through 14.
We evaluate the exit criterion in \eqref{eq:exit} on the unmodified residual and use the corrected state $h_k$ as the input to the next pass or for readout at exit.

\begin{table}[!b]
\caption{\textbf{Huginn on 5,078 math problems.} Layers saved and end-to-end speedups are relative to native early exit. TAPS and Broyden use FlyingStart. Shading marks full-rank \ours{} with a refitted warm start (\cref{app:exit-settings,fig:app-latency}).}
\label{tab:leap-main}
\centering
\small
\renewcommand{\arraystretch}{1.12}
\setlength{\tabcolsep}{2.7pt}
\setlength{\tabcolsep}{1.9pt}
\fontsize{8.6}{10.58}\selectfont
\begin{tabular*}{\linewidth}{@{\extracolsep{\fill}}l*{9}{r}@{}}
\toprule
 & \multicolumn{2}{c}{Decoding depth} & \multicolumn{2}{c}{Speedup $\uparrow$} & \multicolumn{5}{c}{Accuracy (\%) $\uparrow$} \\
\cmidrule(lr){2-3}\cmidrule(lr){4-5}\cmidrule(l){6-10}
Method & Layers/token $\downarrow$ & Saved $\uparrow$ & Batch 1 & Batch 16 & GSM8K & SVAMP & MultiArith & ASDiv & \textbf{All} \\
\midrule
\multicolumn{10}{@{}l}{\textbf{A}\quad\emph{Standard threshold for baselines and a stricter threshold for LeapStep}} \\
Native (early exit) & 47.49 & 0.0\% & 1.00$\times$ & 1.00$\times$ & 35.48 & 54.30 & 80.00 & 62.25 & 55.83 \\
FlyingStart & 40.48 & 14.8\% & 1.18$\times$ & 1.40$\times$ & 33.21 & \textbf{55.30} & 80.67 & 63.46 & 56.03 \\
+ TAPS (BB) & 36.95 & 22.2\% & 1.22$\times$ & 1.49$\times$ & 35.56 & 54.80 & 80.00 & 63.22 & 56.36 \\
+ Broyden ($m{=}8$) & 36.42 & 23.3\% & 1.24$\times$ & 1.43$\times$ & 34.72 & 53.90 & 79.17 & \textbf{63.92} & 56.16 \\
\leapband\leapname & \textbf{33.55} & \textbf{29.4\%} & \textbf{1.45}$\times$ & \textbf{1.82}$\times$ & \textbf{35.63} & 53.40 & \textbf{81.50} & 63.83 & \textbf{56.54} \\
\midrule
\multicolumn{10}{@{}l}{\textbf{B}\quad\emph{Approximately 32 layers per token}} \\
FlyingStart & 32.23 & 32.1\% & 1.40$\times$ & 1.68$\times$ & 32.22 & 52.60 & 76.00 & 61.51 & 53.86 \\
+ TAPS (BB) & \textbf{31.14} & \textbf{34.4\%} & 1.37$\times$ & 1.66$\times$ & 30.78 & 52.00 & 76.33 & 60.95 & 53.17 \\
+ Broyden ($m{=}8$) & 32.37 & 31.8\% & 1.40$\times$ & 1.55$\times$ & 32.98 & \textbf{53.40} & 77.17 & 61.51 & 54.35 \\
\leapband\leapname & 31.37 & 33.9\% & \textbf{1.51}$\times$ & \textbf{1.95}$\times$ & \textbf{34.34} & 53.30 & \textbf{80.00} & \textbf{63.83} & \textbf{56.01} \\
\bottomrule
\end{tabular*}
\end{table}

\section{Experiments: How much can \ours{} accelerate}\label{sec:exp}\label{sec:setup}

We evaluate \ours{} on eight benchmarks.
For free generation, we report answer accuracy, layers per token and end-to-end time.
To isolate the effect of a correction, we also replay identical prefixes and compare depth at matched next-token agreement with full-depth decoding.

\subsection{End-to-end speed and accuracy on Huginn}\label{sec:rq1}

We use greedy decoding on 5,078 problems from GSM8K, SVAMP, MultiArith and ASDiv \citep{cobbe2021gsm8k,patel2021svamp,roy2015multiarith,miao2020asdiv}.
We select exit thresholds on development data and time inference on A100 GPUs, including prefill (\cref{app:protocol,app:main-full}).
Our main configuration uses a refitted warm start and full-rank maps with two refits.

\noindent\textbf{Speed at comparable accuracy.}
Relative to native early exit, \ours{} reduces mean depth from 47.49 to 31.37 layers per token (\textbf{33.9\%}) while accuracy changes from 55.83\% to 56.01\% (\cref{tab:leap-main}).
At batch size 16, \ours{} achieves a \textbf{$1.95\times$ speedup} over native early exit and $3.5\times$ over fixed 32-pass decoding.
At batch size one, the speedup over native early exit is $1.51\times$ (\cref{fig:app-latency}).

\begin{figure}[!t]
  \centering
  \begin{minipage}[c]{0.48\linewidth}
    \includegraphics[width=\linewidth]{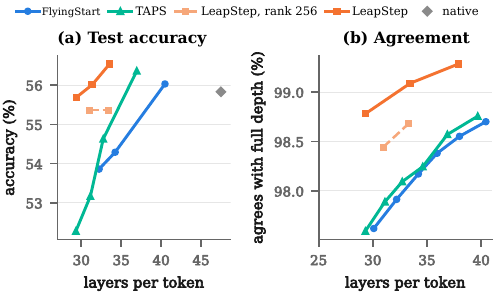}
  \end{minipage}\hfill
  \begin{minipage}[c]{0.49\linewidth}
    \captionsetup{font=footnotesize,justification=raggedright}
    \caption{\textbf{Decoding depth, accuracy and agreement.} (a) Free generation on 5,078 math problems. (b) Agreement with 32-pass decoding on the first 1,000 GSM8K test problems. Solid orange uses the refitted warm start and full-rank maps. Dashed orange uses the original warm start and rank 256.}
\label{fig:pareto}
  \end{minipage}
\end{figure}

\noindent\textbf{Accuracy at comparable depth.}
At roughly 32 layers per token, \ours{} leads TAPS by 2.84 percentage points and Broyden by 1.65 (\cref{tab:leap-main}B and \cref{fig:pareto}).
With the original warm start held fixed, \ours{} also saves more layers than either method at equal next-token agreement with 32-pass decoding (\cref{tab:leap-models}).
A separate preregistered study with the original warm start confirmed the advantage over TAPS at matched depth.
It did not establish non-inferiority to native early exit within a one-point margin (\cref{app:confirm}).

\Needspace{9\baselineskip}
\subsection{Which design choices matter on Huginn?}\label{sec:matched}

\noindent\textbf{Predicting the turn.}
The perpendicular component accounts for most of the reduction in squared error (\cref{sec:dynamics}).
We apply each component separately to test whether this advantage carries over to early exit.
At matched next-token agreement with 32-pass decoding, the perpendicular component saves \textbf{3.70 layers per token} over FlyingStart, more than twice the 1.80 saved by the parallel component (\cref{tab:app-e5dec}).

\begin{table}[!b]
\centering
\caption{\textbf{Prediction and supervision on Huginn.} Free generation on 5,078 math problems. A shows the accuracy gain of \ours{} over each baseline. B reports layers per token and accuracy (\%) for supervised fine-tuning (SFT) and displacement fitting. The linear map uses no refitting. Accuracy gaps (points) and paired intervals (95\% in B) are rounded separately.}
\label{tab:shortcuts}
\small
\renewcommand{\arraystretch}{1.02}
\setlength{\tabcolsep}{2.2pt}
\begin{tabular*}{\linewidth}{@{\extracolsep{\fill}}lrrr@{}}
\toprule
\multicolumn{4}{@{}l}{\textbf{A}\quad\emph{One prediction followed by a fixed number of passes or early exit}} \\
Method & Layers/token & Accuracy (\%) & \ours{} $-$ baseline \\
\midrule
Immediate readout & 32.00 & 53.62 & $+2.4\,[+1.5,+3.3]$\\
One further pass & 32.00 & 54.08 & $+1.9\,[+1.1,+2.8]$\\
Two further passes & 32.00 & 54.06 & $+2.0\,[+1.1,+2.8]$\\
Early exit & 32.47 & 55.85 & $+0.2\,[-0.6,+0.9]$\\
\leapband\leapname{} (full rank, two refits) & \textbf{31.37} & \textbf{56.01} & --\\
\midrule
\multicolumn{4}{@{}l}{\textbf{B}\quad\emph{Supervision at approximately 35.14 million parameters per correction architecture}} \\
Predictor & SFT & Displacement & Displacement $-$ SFT \\
\midrule
Linear (rank 256) & $33.02$ / $53.47$ & $\mathbf{31.69}$ / $\mathbf{55.36}$ & $+1.89\,[+0.83,+2.95]$ \\
MLP & $33.59$ / $53.37$ & $\mathbf{30.87}$ / $\mathbf{54.71}$ & $+1.34\,[+0.20,+2.44]$ \\
\bottomrule
\end{tabular*}
\end{table}

\noindent\textbf{Revising a prediction.}
After a single prediction, continuing until early exit gives higher accuracy than reading out immediately or after one or two more passes (\cref{tab:shortcuts}A).
Compared with a single prediction followed by early exit, \ours{} saves 1.10 layers per token at similar accuracy (56.01\% vs.\ 55.85\%).

\begin{figure}[t]
\centering
\includegraphics[width=.83\linewidth]{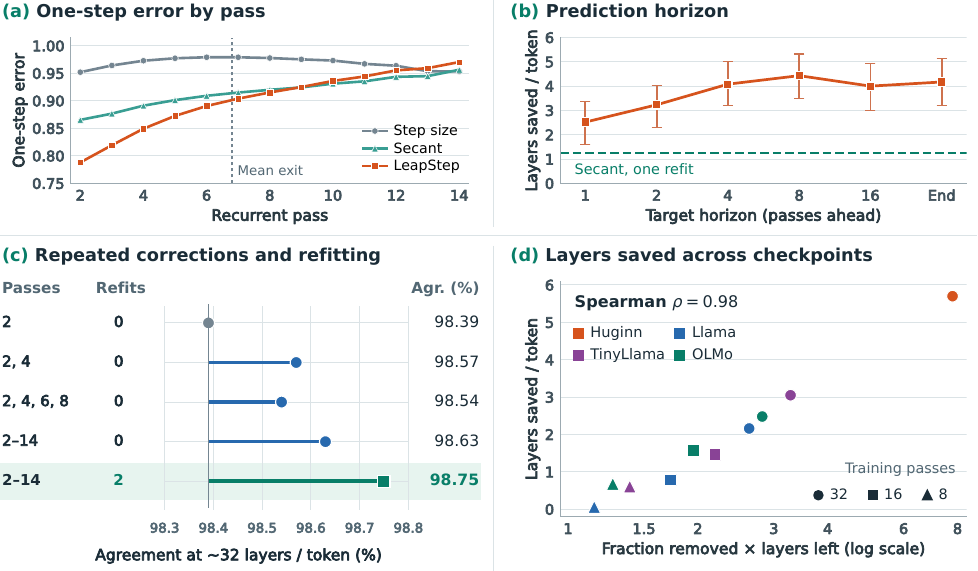}
\captionsetup{font=footnotesize,skip=3pt}
\caption{\textbf{Which corrections accelerate decoding?} (a) One-step error for the target $h_{32}$. (b) Layers saved over FlyingStart at equal agreement, with intervals where available. (c) Agreement with 32-pass decoding at approximately 32 layers per token. Only the last row includes two refits. (b,c) use 400 development questions. (d) Layers saved at equal agreement under held-out teacher-forced evaluation.}
\label{fig:why}
\end{figure}

\noindent\textbf{Choosing the target.}
For both a linear map and an MLP, fitting the remaining displacement yields higher accuracy with fewer layers than supervised fine-tuning on correct answers (\cref{tab:shortcuts}B).
Even a target four passes ahead captures most of the savings from predicting the final state (\cref{fig:why}b).

\begin{figure}[!t]
\centering
\begin{minipage}[c]{.475\linewidth}
\includegraphics[width=\linewidth]{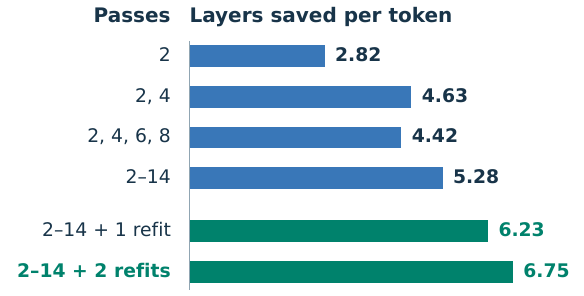}
\end{minipage}\hfill
\begin{minipage}[c]{.485\linewidth}
\captionsetup{justification=raggedright,singlelinecheck=false}
\caption{\textbf{How much does refitting save?} Bars show layers saved per token over FlyingStart at 98.5\% next-token agreement with 32-pass decoding on Huginn (\cref{fig:prediction-depth}b). Blue bars vary the corrected passes without refitting. Green bars keep passes 2--14 fixed and refit on corrected trajectories.}
\label{fig:refit-savings}
\end{minipage}
\end{figure}

\noindent\textbf{Timing and refitting the corrections.}
One-step error for \ours{} rises over the early passes (\cref{fig:why}a).
Before refitting, correcting passes two and four saves nearly as many layers as correcting passes 2--14 (\cref{fig:refit-savings}).
For passes 2--14, two refits raise agreement from 98.63\% to 98.75\% at roughly 32 layers per token (\cref{fig:why}c).

\subsection{How do savings vary across tasks and models?}\label{sec:transfer}\label{sec:why}

\noindent\textbf{Transfer beyond math.}
In a separate experiment, we fit rank-256 maps on GSM8K and evaluate Huginn on five equally weighted suites (Math, BBH, IFEval, HumanEval and MBPP).
Compared with FlyingStart, \ours{} reduces mean depth from 40.11 to 36.92 layers per token, with a 0.55-point drop in mean score (\cref{fig:app-transfer}).
Savings range from 1.09 layers on HumanEval to 7.99 on Math.
TAPS scores higher on both coding suites (\cref{app:tasks}).

\noindent\textbf{Computation left after a warm start.}
Across Huginn and nine retrofits \citep{mcleish2025retrofit}, we measure how much closer the correction brings the state to its target at pass two.
Multiplying this fractional improvement by the recurrent layers left after pass one under FlyingStart gives a score that correlates with layers saved at equal agreement ($\rho=0.98$, \cref{fig:why}d).
After accounting for training depth on the retrofits, remaining layers rank the savings better than prediction quality (\cref{app:pred-e6}).
On recurrent Llama, TinyLlama and OLMo, starting corrections at pass one saves additional layers (\cref{tab:retro-main}).
On retrofits trained for eight passes, \ours{} saves less than one layer per token at equal agreement (\cref{app:transfer}).

\Needspace{6\baselineskip}
\subsection{Can a single prediction replace an entire pass?}\label{sec:limits}

We now read out the corrected state immediately, without giving the block another pass to revise it.

\noindent\textbf{Replacing the second pass on LoopUS.}
On LoopUS \citep{park2026loopus}, we predict the second update from the first.
State and residual predictors achieve similar accuracy in this setting (\cref{tab:loop-input}).
Compared with two passes, \ours{} saves 47.2\% of layers on LoopUS-1.7B and 47.8\% on LoopUS-4B, yielding $1.69\times$ and $1.79\times$ end-to-end speedups at batch size 16 (\cref{tab:app-loopus-wall}).
Accuracy drops by 0.12 and 0.61 percentage points, respectively.
Only the 1.7B model meets the prespecified one-point non-inferiority criterion (\cref{app:loopus}).

\noindent\textbf{Choosing the target pass on Ouro.}
On both Ouro models, a correction at pass three brings the state closer to pass four (\cref{app:ouro}).
On held-out GSM8K questions, accuracy rises by 8.8 points on Ouro-1.4B and falls by 4.8 points on Ouro-2.6B.
On the larger model, three uncorrected passes already outperform four.
For direct readout, these results suggest selecting the target pass by validation accuracy.

\section{Conclusion}\label{sec:conclusion}
A single update can predict how the trajectory will turn. The direction of prediction error affects how quickly the model exits. \ours{} uses each early residual to predict the remaining displacement and refits its matrices on corrected trajectories. On Huginn at batch size 16, \ours{} with a refitted warm start achieves a $3.5\times$ end-to-end speedup over fixed 32-pass decoding and $1.95\times$ over native early exit. On LoopUS, replacing a single pass saves nearly half the layers.

\Needspace{8\baselineskip}
\section*{Related Work}\label{sec:related}

\paragraph{Predicting later states.}
Recurrent Transformers can learn to allocate depth or follow shorter trajectories \citep{dehghani2019ut,stars2026,jeddi2026loopformer,kuo2026stopping}. At inference time, intermediate states support early exit and shortcuts to deeper representations \citep{schuster2022confident,yomdin2023jump,liu2026loopcd}. One-Loop Inference \citep{zhao2026oneloop} uses ridge regression with an intercept to predict a final or penultimate state from the first loop. \ours{} applies repeated residual corrections and refits on corrected trajectories. We also compare against a single prediction followed by early exit (\cref{tab:shortcuts}).

\paragraph{Learning iterative updates.}
Broyden's method and Anderson acceleration use recent iterates to estimate an update online \citep{broyden1965,walker2011anderson}. LISTA and ALISTA learn iterations for sparse coding \citep{gregor2010lista,chen2018lista,liu2019alista}. Other approaches learn descent directions or equilibrium solvers across examples \citep{xiong2013sdm,bai2019deq,bai2022hyperdeq,lin2026cdeq}. We fit the remaining displacement to a finite reference depth. The same objective applies when a model has only two useful passes. Rectifying Latent Dynamics (RLD) trains a residual rectifier and depth modulator with task supervision \citep{liu2026rld}. We compare answer supervision with fitting the remaining displacement for each predictor (\cref{tab:shortcuts,app:training-controls}).

\paragraph{Speculation and deferred computation.}
Speculative decoding methods such as LayerSkip and EAGLE draft future tokens for parallel verification \citep{leviathan2023speculative,elhoushi2024layerskip,li2024eagle}. FREE, DEED and Loop-Behind batch deferred computation or cache updates across token positions \citep{bae2023free,tang2024deed,gong2026loopbehind}. \ours{} predicts the remaining displacement for the current token. Its approximation can change the token that the model emits.

\begingroup\footnotesize\setstretch{0.965}\setlength{\bibsep}{1pt}

\endgroup

\begin{figure}[H]
\centering
\includegraphics[width=.94\linewidth]{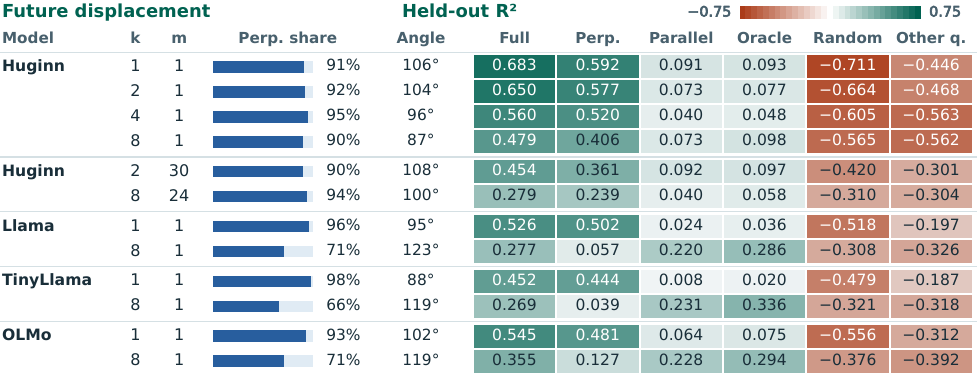}
\caption{\textbf{Direction of the remaining displacement.} Bars give the perpendicular share of squared displacement. Angles are medians. The tiles show how much squared error each correction removes.}
\label{fig:app-directions}
\end{figure}

\clearpage
\appendix
\small
\setlength{\parskip}{2.5pt plus .5pt}
\setlength{\abovedisplayskip}{5pt}
\setlength{\belowdisplayskip}{5pt}
\setlength{\intextsep}{5pt plus 1pt minus 1pt}
\setlength{\textfloatsep}{10pt plus 2pt minus 2pt}
\titlespacing*{\section}{0pt}{10pt}{5pt}
\titlespacing*{\subsection}{0pt}{8pt}{4pt}
\titlespacing*{\paragraph}{0pt}{5pt}{0.6em}
\captionsetup{font=footnotesize,skip=5pt}
\begingroup
\setlength{\parskip}{1pt}
\setlength{\abovedisplayskip}{3pt}
\setlength{\belowdisplayskip}{3pt}
\section{Why prediction error affects early exit}\label{app:theory}
\subsection{Repeated corrections}\label{app:corrected}
\paragraph{Proof of the proposition in \cref{sec:horizon-theory}.} For $F(h)=Jh+b$, differences cancel $b$. Summing $Jr_k,\ldots,J^m r_k$ from the current state gives $f_k+P_m r_k=F^{m+1}(h_{k-1})$ with $P_m$ as in \eqref{eq:finite}. A map $C_k=P_m+E_k$ therefore gives
\[
 h_k=F^{m+1}(h_{k-1})+E_k r_k,\qquad
 r_{k+1}=F(h_k)-h_k=\underbrace{[J^{m+1}-(I-J)E_k]}_{M_k}r_k .
\]
Over $n$ corrected passes the residual is $M_{k+n-1}\cdots M_k r_k$. If all factors have norm at most $q<1$ in a common induced norm, submultiplicativity gives $\|r_{k+n}\|\le q^n\|r_k\|$. A sufficient condition is $\|J^{m+1}\|+\|I-J\|\|E_k\|\le q$ at every pass. $\square$

\paragraph{Fixed points.} Every correction vanishes when $r_k=0$. Yet for $F(h)=h/2$ and $C_k=4$, the origin remains fixed while each pass multiplies the residual by $-1.5$. With $\rho(J)<1$, the exact maps approach $P_\infty=J(I-J)^{-1}$. The secant relation $P_\infty(r_k-r_{k+1})=r_{k+1}$ then holds on an uncorrected affine trajectory. Huginn uses a finite target $h_{32}$.

\subsection{Nonlinear blocks and refitting}\label{app:refit-theory}
For a smooth block, a prediction error $e$ at a target $z$ changes the residual by
\[
 [F(z+e)-(z+e)]-[F(z)-z]=\left(\int_0^1 DF(z+te)\,dt-I\right)e .
\]
For repeated corrections, write $B_j=I+D_j$ for the map used to collect data, so $h_j=h_{j-1}+B_jr_j$. Define
\[
 G_j=\int_0^1 DF_j(h_{j-1}+t B_jr_j)\,dt,\quad
 M_j=I-(I-G_j)B_j,\quad d_j=F_{j+1}(h_j)-F_j(h_j).
\]
Adding and subtracting $F_j(h_j)$ gives $r_{j+1}=M_jr_j+d_j$. The fixed prefix in Huginn gives $d_j=0$. With pass-specific caches, $d_j$ can be nonzero. At early exit, \eqref{eq:exit} bounds the next residual by $\|M_j\|\varepsilon\|f_j\|+\|d_j\|$, which may exceed $\varepsilon\|h_j\|$.

\paragraph{What the refit learns.} With fixed context, summing the corrected updates gives
\[
 h_K-f_k=\left[D_k+\sum_{j=k+1}^{K}B_jM_{j-1}\cdots M_k\right]r_k .
\]
The term $D_k$ appears because the target is measured from $f_k$. The matrix in brackets can vary by token and trajectory. Equation~\eqref{eq:ridge-sol} fits a shared map to these displacements, weighting each trajectory by $r_kr_k^\top$ before regularization.

\paragraph{Why the two directions add.}
The squared error reduction $g(c)=2\Delta^\top c-\|c\|^2$ satisfies $g(c_\parallel+c_\perp)=g(c_\parallel)+g(c_\perp)$ by orthogonality. Divide both sums by $\sum_i\|\Delta_i\|^2$ for \cref{fig:app-directions}. Layer savings need not add because each correction changes later updates.

\par\vfill
\begin{figure}[H]
\centering
\includegraphics[width=.84\linewidth]{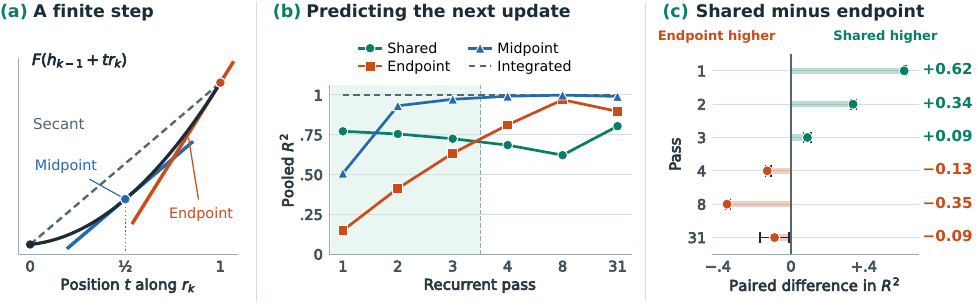}
\caption{\textbf{Local and shared predictions of the next update.} (a) A finite step samples a range of derivatives. (b) All predictors use identical FP32 states and frozen prefix caches for 2,719 token positions from 32 Huginn questions. (c) Paired differences between the shared map and endpoint derivative (\cref{tab:app-jvp-one}).}
\label{fig:local-shared}\label{fig:jacobian}
\end{figure}

\endgroup

\clearpage
\begin{table}[H]
\caption{\textbf{Held-out $R^2$ across models.} Mat. is the full matrix. Sc. is the better scalar or diagonal fit, while \cref{fig:first-update}a shows the scalar alone. From pass one we predict the next update or the last stored state. Late spans passes 8--12 (Ouro, 3--4). Dashes mark duplicate or unavailable targets.}

\label{tab:pred-full}
\centering
\small
\renewcommand{\arraystretch}{1.08}
\setlength{\tabcolsep}{2pt}
\begin{tabular*}{\columnwidth}{@{\extracolsep{\fill}}lrrrrrr@{}}
\toprule
 & \multicolumn{2}{c}{First, $m{=}1$} & \multicolumn{2}{c}{First, to end} & \multicolumn{2}{c}{Late} \\
\cmidrule(lr){2-3}\cmidrule(lr){4-5}\cmidrule(lr){6-7}
Model & Mat. & Sc. & Mat. & Sc. & Mat. & Sc. \\
\midrule
Huginn, warm start & \textbf{0.64} & $-$0.04 & \textbf{0.43} & 0.05 & \textbf{0.29} & 0.02 \\
Huginn, random start & \textbf{0.70} & $-$0.06 & \textbf{0.51} & 0.08 & \textbf{0.43} & 0.01 \\
\addlinespace[1.8pt]
Recurrent Llama & \textbf{0.44} & 0.02 & \textbf{0.42} & 0.03 & 0.27 & \textbf{0.30} \\
Recurrent TinyLlama & \textbf{0.36} & $-$0.02 & \textbf{0.38} & 0.00 & 0.13 & \textbf{0.14} \\
Recurrent OLMo & \textbf{0.48} & 0.00 & \textbf{0.47} & 0.04 & \textbf{0.31} & 0.27 \\
\addlinespace[1.8pt]
LoopUS-1.7B & \textbf{0.83} & $<\!-1$ & -- & -- & -- & -- \\
LoopUS-4B & \textbf{0.66} & $<\!-1$ & -- & -- & -- & -- \\
\addlinespace[1.8pt]
Ouro-1.4B & \textbf{0.23} & $-$0.01 & \textbf{0.25} & $-$0.09 & \textbf{0.05} & $-$0.07 \\
Ouro-2.6B & \textbf{0.25} & $-$0.04 & \textbf{0.24} & $-$0.21 & \textbf{0.04} & $-$0.06 \\
\midrule
Qwen3-4B (not looped) & \textbf{0.47} & $-$0.05 & \textbf{0.33} & $-$0.60 & \textbf{0.43} & $-$0.08 \\
\bottomrule
\end{tabular*}
\end{table}

\section{Predicting recurrent updates}\label{app:pred}
\subsection{What one update predicts}\label{app:pred-protocol}
We split GSM8K questions before sampling token positions. On Huginn, each recurrent layer reuses one cache slot per token. Every pass reads the same prefix and overwrites the current slot. Later tokens read the last executed pass. Skipped passes write nothing.

For the warm start we use 208 calibration, 48 validation and 256 held-out training questions (5,881 evaluated positions). The retrofits, LoopUS and Ouro use 192 calibration and 64 validation questions each. We evaluate on 200 development questions per model, except for 100 on LoopUS. We replay two-pass LoopUS and four-pass Ouro continuations with their native cache rules.

\paragraph{Scoring.} We fit \eqref{eq:ridge-sol} without an intercept and choose the penalty on validation questions. The centered score in \cref{fig:first-update} is
\[
 R^2=1-\frac{\sum_i\|\Delta_i-\widehat\Delta_i\|^2}{\sum_i\|\Delta_i-\bar\Delta_{\rm cal}\|^2}.
\]
A negative score means the calibration mean predicts better. For the directional analysis below, we replace the mean by zero to measure improvement over an unmodified pass.

\par\vfill

\clearpage

\begin{table}[H]
\caption{\textbf{Direction controls on Huginn.} We replay 400 development questions at $\varepsilon=0.085$. Layers saved are relative to FlyingStart at equal next-token agreement or negative log-likelihood (NLL). Dashes indicate no overlap.}
\label{tab:app-e5dec}
\centering
\small
\begin{tabular}{@{}lrrrrr@{}}
\toprule
Correction & Layers & Agreement & NLL & Saved (agr.) & Saved (NLL) \\
\midrule
full correction & \textbf{31.25} & 98.27 & 0.1916 & \textbf{4.84} & \textbf{5.78} \\
perpendicular part & 36.06 & 98.65 & 0.1899 & 3.70 & 3.31 \\
parallel part & 35.84 & 98.46 & 0.1908 & 1.80 & 2.29 \\
random direction, same norm & 51.86 & \textbf{98.91} & \textbf{0.1882} & -- & -- \\
another question's, same norm & 84.03 & 98.67 & 0.1898 & $-$44.07 & $-$44.60 \\
\bottomrule
\end{tabular}
\end{table}

\begin{table}[H]
\caption{\textbf{Next-update prediction on Huginn.} Pooled $R^2$ and paired differences (shared minus endpoint), rounded independently. Bold compares the shared map and endpoint only.}
\label{tab:app-jvp-one}
\centering
\small
\renewcommand{\arraystretch}{1.09}
\begin{tabular*}{\linewidth}{@{\extracolsep{\fill}}rrrrrr@{}}
\toprule
Pass & Shared & Endpoint & Midpoint & Integrated & Paired difference \\
\midrule
1 & \textbf{0.772} & 0.149 & 0.508 & 1.000 & $+0.62\,[+0.62,+0.63]$ \\
2 & \textbf{0.755} & 0.413 & 0.932 & 1.000 & $+0.34\,[+0.33,+0.36]$ \\
3 & \textbf{0.725} & 0.634 & 0.973 & 1.000 & $+0.09\,[+0.07,+0.11]$ \\
4 & 0.685 & \textbf{0.812} & 0.992 & 1.000 & $-0.13\,[-0.14,-0.11]$ \\
8 & 0.622 & \textbf{0.970} & 0.999 & 1.000 & $-0.35\,[-0.36,-0.33]$ \\
31 & 0.804 & \textbf{0.897} & 0.991 & 1.000 & $-0.09\,[-0.17,-0.01]$ \\
\bottomrule
\end{tabular*}
\end{table}

\subsection{What happens after a correction}\label{app:pred-e3}
\paragraph{Direction.} We project each rank-256 correction onto the residual and its orthogonal complement. The reductions in squared error add on a fixed trajectory. Applying either component changes later inputs, so the layers saved need not add.

\paragraph{Local derivatives.}\label{sec:local}
For a smooth block with fixed context, $r_{k+1}=F(h_k)-F(h_{k-1})=\int_0^1 DF(h_{k-1}+tr_k)r_k\,dt$ on native trajectories. We compare the integral, the endpoint ($t=1$), the midpoint ($t=1/2$) and the shared map on the same 2,719 positions from 32 questions, varying only the current state with frozen prefix caches in FP32. The shared map beats the endpoint through pass three. The midpoint already beats the map at pass two (\cref{fig:jacobian,tab:app-jvp-one}).

\paragraph{Direct prediction.} On Huginn, predicting pass eight at pass four improves agreement by 0.97 points $[0.68,1.27]$. Free-generation accuracy rises from 2.5\% to 4.5\%, versus 31.0\% at pass eight. When native passes continue after a four-pass jump at pass eight, agreement changes by $-0.09$ points $[-0.17,-0.02]$.

\par\vfill

\begin{figure}[H]
\centering
\includegraphics[width=.86\linewidth]{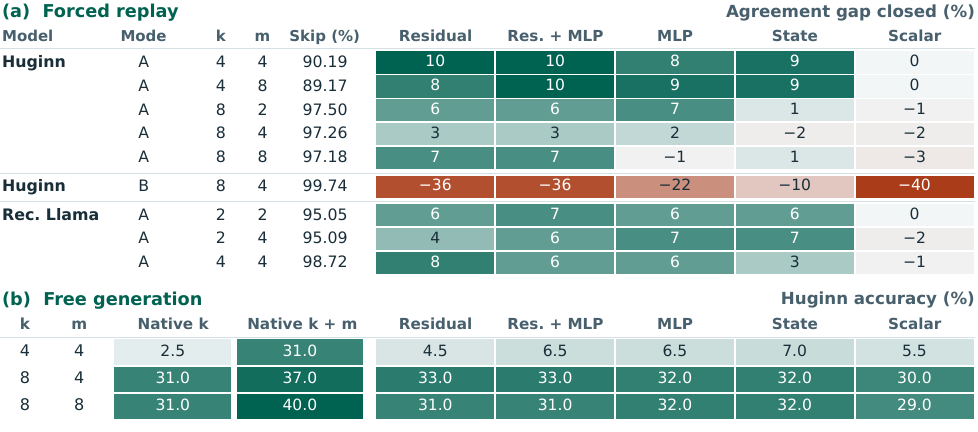}
\caption{\textbf{Replacing passes with a single prediction.} (a) Fraction of the gap in next-token agreement closed on identical prefixes. (b) Free-generation accuracy with a random start on 200 development questions.}
\label{fig:app-jumps}
\end{figure}

\clearpage
\begin{algorithm}[H]
\caption{Decoding one Huginn token with \ours{}}\label{alg:leap}
\begin{algorithmic}[1]
\STATE Initialize $h_0$ with the warm start.
\FOR{$k=1,\ldots,32$}
\STATE $f_k\gets F(h_{k-1})$, \quad $r_k\gets f_k-h_{k-1}$
\STATE $h_k\gets f_k+C_kr_k$ if $2\le k\le14$, otherwise $h_k\gets f_k$
\IF{$\|r_k\|_2\le\varepsilon\|f_k\|_2$ or $k=32$}
\STATE Save $h_k$ for the next token and return the readout of $h_k$.
\ENDIF
\ENDFOR
\end{algorithmic}
\end{algorithm}

\begin{table}[H]
\caption{\textbf{Correction cost for passes 2--14.} BF16 size in MB (MiB), resident memory in MB and added time at batch size one.}
\label{tab:app-orca-storage}
\centering
\small
\setlength{\tabcolsep}{4pt}
\begin{tabular}{lcrccc}
\toprule
Structure & Matrices & Parameters & BF16 & Resident & ms/pass \\
\midrule
Rank 256 per pass & 13 pairs $256\times5{,}280$ & 35,143,680 & 70.3 (67.0) & 70.3 & 0.063 \\
Full rank per pass & $13\times5{,}280^2$ & 362,419,200 & 724.8 (691.3) & 736.1 & 0.092 \\
\bottomrule
\end{tabular}
\end{table}

\section{Fitting and decoding}\label{app:setup}
\subsection{Calibration on Huginn}\label{app:algorithm}
\paragraph{Warm start.} Following \citet{li2026flyingstart}, we fit FlyingStart on 480 WikiText-2 and 160 GSM8K sequences of 512 tokens, with another 48 and 16 for validation. To refit the warm start, we run the rank-256 decoder with two refits on 192 questions. We regress the error of the original start on the token embedding, previous exit state and bias. We choose the ridge penalty on 64 more questions.

\paragraph{Residual corrections.} With the refitted warm start, we sample 20\% of generated positions from 768 GSM8K training questions without solutions. Low-rank maps produce the first corrected trajectories. We select $\lambda_k\in\{0.01,0.03,0.1,0.3,1,3\}$ on 256 separate questions. The two full-rank refits pool 28,161 and 42,310 positions. Refitting the warm start and maps took 2.5 GPU-hours.

\subsection{Evaluation and baselines}\label{app:protocol}
We use 400 development questions for thresholds and 1,600 more for selection. Huginn and the retrofits share eight examples, 32-pass prefill and the first token. Greedy decoding allows 256 new tokens. Math comprises 1,319 GSM8K, 1,000 SVAMP, 600 MultiArith and 2,159 single-answer ASDiv problems. We report paired 95\% intervals from 4,000 problem resamples stratified by task unless stated otherwise.

\paragraph{TAPS and Broyden.} TAPS (BB) resets at each token. The first two passes take unit steps, then the Barzilai--Borwein controller uses $\gamma=1.5$, $\rho=0.275$, $\beta=0.8$, $\epsilon=10^{-8}$ and step sizes clipped to $[0.8,1.2]$ \citep{taps2026}. Broyden starts at $-I$ and retains eight updates without damping \citep{broyden1965,bai2019deq}.

\subsection{Supervision controls}\label{app:training-controls}
\Cref{tab:shortcuts}B varies supervision within each architecture. A shared-gate adaptation of RLD on Huginn \citep{liu2026rld} scores 43.97\% at seven passes and 33.50\% with early exit.

\par\vfill

\subsection{Exit thresholds}\label{app:exit-settings}

\noindent\begin{minipage}{\linewidth}
\small
\begin{tabular*}{\linewidth}{@{\extracolsep{\fill}}lrrrrr@{}}
\toprule
Comparison & Native & FlyingStart & TAPS & Broyden & \ours{} \\
\midrule
\Cref{tab:leap-main}, upper panel & 0.085 & 0.085 & 0.085 & 0.085 & 0.035 \\
\Cref{tab:leap-main}, matched compute & -- & 0.150 & 0.130 & 0.115 & 0.042 \\
\Cref{tab:retro-main}, standard threshold & 0.085 & 0.085 & 0.085 & -- & 0.085 \\
\bottomrule
\end{tabular*}
\end{minipage}

\clearpage
\begin{figure}[H]
\centering
\includegraphics[width=\linewidth]{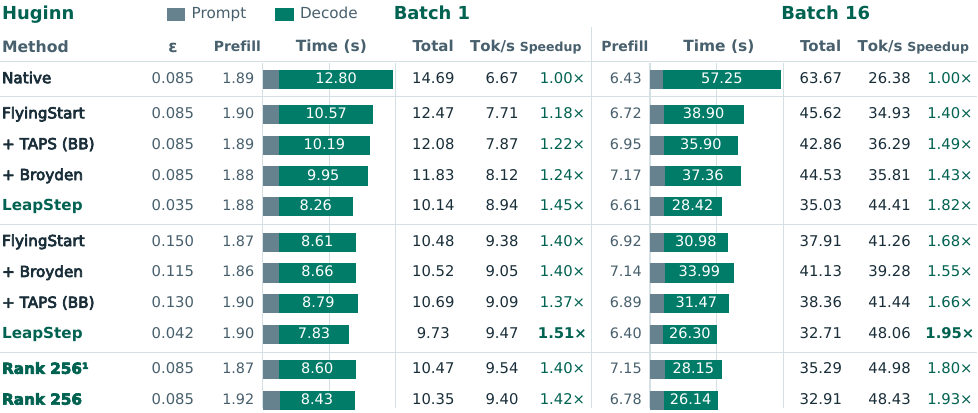}
\caption{\textbf{End-to-end latency relative to native early exit.} At batch size 16, \ours{} with $\varepsilon=0.042$ takes 32.71\,s versus 63.67\,s ($1.95\times$). The $3.5\times$ result uses fixed 32-pass decoding as the baseline. Both include prefill. The superscript 1 denotes one refit.}
\label{fig:app-latency}
\end{figure}

\section{Huginn results}\label{app:huginn}
\subsection{Accuracy and end-to-end speedup}\label{app:main-full}
At the operating points in \cref{tab:leap-main}B, the paired accuracy gains are 2.84 points $[1.89,3.78]$ over TAPS and 1.65 $[0.79,2.48]$ over Broyden. Relative to native early exit, the difference is $+0.18$ points $[-0.65,+0.97]$.

We interleave BF16 runs on shared A100 80GB GPUs after warm-up. We include tokenization, prefill, decoding, corrections and detokenization. Loading, CUDA graph capture and scoring are excluded. We time 40 single requests and four batches of 16 twice, reversing the batch order on repeat.

\subsection{Preregistered comparison}\label{app:confirm}
\begin{figure}[H]
\centering
\includegraphics[width=.97\linewidth]{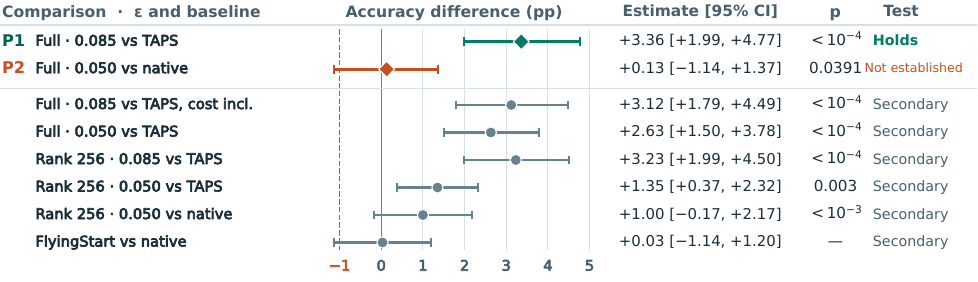}
\caption{\textbf{Paired accuracy differences on the preregistered split.} We interpolate TAPS accuracy at matched depth in each of 10,000 bootstrap samples. The dashed line marks the margin. Secondary tests are unadjusted.}
\label{fig:app-confirmation}
\end{figure}

After exploratory comparisons on Math, we fixed the protocol before evaluating 2,996 unused GSM8K questions. The full-rank configuration used the original warm start, 256 calibration questions and two refits. We tested superiority to TAPS at matched decoding depth, then non-inferiority to native early exit with a one-point margin (one-sided $\alpha=0.025$). \Cref{fig:app-confirmation} shows that the full-rank map outperformed TAPS at matched depth. Against native early exit, the lower bound was $-1.14$ points. Non-inferiority was not established.

\par\vfill

\clearpage

\begin{table}[H]
\caption{\textbf{Original warm start without refitting.} Errors by pass on 4,766 positions. Generation uses 400 development questions at $\varepsilon=0.085$. Paired differences give layers saved and accuracy points gained by the residual predictor over each row.}
\label{tab:solver-controls}
\centering
\footnotesize
\setlength{\tabcolsep}{1pt}
\setlength{\tabcolsep}{0.8pt}
\fontsize{8}{9.84}\selectfont
\begin{tabular*}{\linewidth}{@{\extracolsep{\fill}}lrrrrrrrrr@{}}
\toprule
& \multicolumn{5}{c}{One-step error $\downarrow$} & \multicolumn{2}{c}{Generation} & \multicolumn{2}{c}{Paired difference}\\
\cmidrule(lr){2-6}\cmidrule(lr){7-8}\cmidrule(l){9-10}
Method & 2 & 3 & 6 & 10 & Mean & Layers & Acc.\ (\%) & Layers & Points \\
\midrule
FlyingStart & 1.000 & 1.000 & 1.000 & 1.000 & 1.000 & 40.09 & 38.25 & $+8.12$\ci{$+7.96$}{$+8.28$} & $+0.50$\ci{$-2.75$}{$+3.75$} \\
Projection & 1.008 & 1.006 & 1.001 & 1.000 & 1.004 & -- & -- & -- & -- \\
Direct state & 1.190 & 1.553 & 3.801 & 11.783 & 4.582 & -- & -- & -- & -- \\
State & 0.799 & 0.838 & 0.942 & 0.989 & 0.892 & 47.17 & 38.00 & $+15.20$\ci{$+14.95$}{$+15.44$} & $+0.75$\ci{$-3.00$}{$+4.50$} \\
Residual MLP & 0.824 & 0.858 & 0.931 & 0.973 & 0.896 & 35.59 & 37.25 & $+3.62$\ci{$+3.54$}{$+3.69$} & $+1.50$\ci{$-1.25$}{$+4.25$} \\
History mixer & 0.947 & 0.942 & 0.947 & \textbf{0.931} & 0.941 & 34.37 & 35.75 & $+2.40$\ci{$+2.30$}{$+2.51$} & $+3.00$\ci{$+0.00$}{$+6.00$} \\
Residual & \textbf{0.783} & \textbf{0.814} & \textbf{0.887} & 0.934 & \textbf{0.854} & \textbf{31.97} & \textbf{38.75} & -- & -- \\
\bottomrule
\end{tabular*}
\end{table}

\subsection{One-step error and repeated corrections}\label{app:predictor-sweep}
Both panels of \cref{fig:prediction-depth} use the same one-step error. We average $\|f_k+\widehat{\Delta}_k-h_{32}\|_2/\|f_k-h_{32}\|_2$ over positions, then equally over passes. The original and refitted warm starts generate different positions on the same 256 diagnostic questions.

\paragraph{Original warm start.} We fit on 3,784 of 4,733 positions from 256 questions and select the penalty on 949. In \cref{fig:prediction-depth}a we use rank 256 for State and Residual, measure error at passes 2, 3, 6 and 10, and correct passes 2--14 on 400 GSM8K development questions. Direct prediction replaces the state with $W_k f_k$. Projection removes a scaled component of the previous state \citep{yu2026olt}.

\paragraph{Refitted warm start.} \Cref{fig:prediction-depth}b and \cref{fig:refit-savings} use 14,126 native calibration positions from 768 questions, full-rank linear maps and 4,714 diagnostic positions at passes 2--14. We use these questions to select refit penalties. After two refits, one-step error falls from 0.8343 to 0.8163. On development replay we interpolate layers per token at 98.5\% agreement in each paired bootstrap sample. Correcting passes 2--14 saves 2.46 layers over pass two alone. Two refits save another 1.48 layers, computed before rounding.

\paragraph{Secant control.} Both maps act on $r_k$ at inference. Fitting $r_{k+1}$ from $r_k-r_{k+1}$ puts the response in the input, which can bias the estimate. With one refit and matched rank and data, the displacement fit saves 3.27 more layers $[2.28,4.49]$ on held-out problems.

\subsection{Layers saved at equal agreement or NLL}\label{app:matched-all}
We replay identical prefixes on the first 1,000 GSM8K test problems for Huginn and 2,000 math problems for each retrofit. We interpolate the FlyingStart curve between adjacent exit thresholds. The standard and strict thresholds for \ours{} are 0.085 and 0.070.

\par\vfill

\begin{table}[H]
\caption{\textbf{Layers saved over FlyingStart.} We match next-token agreement (Agr.) or NLL. Rank-256 maps use two refits on Huginn and one on the retrofits. Dashes mark unreported comparisons. The accuracy gap is full-depth minus native development accuracy in points.}
\label{tab:leap-models}
\centering
\small
\renewcommand{\arraystretch}{1.10}
\setlength{\tabcolsep}{1pt}
\begin{tabular*}{\linewidth}{@{\extracolsep{\fill}}l*{8}{r}@{}}
\toprule
 & \multicolumn{2}{c}{Huginn} & \multicolumn{2}{c}{Llama} & \multicolumn{2}{c}{TinyLlama} & \multicolumn{2}{c}{OLMo} \\
\cmidrule(lr){2-3}\cmidrule(lr){4-5}\cmidrule(lr){6-7}\cmidrule(l){8-9}
Method & Agr. & NLL & Agr. & NLL & Agr. & NLL & Agr. & NLL \\
\midrule
Secant, same form & 1.7 & 2.2 & -- & -- & -- & -- & -- & -- \\
Secant (rank 64) & 1.0 & 2.0 & 0.9 & 0.9 & 2.5 & 2.1 & 1.3 & 1.0 \\
TAPS (BB) & 1.4 & 2.2 & 0.6 & 0.5 & 1.6 & 0.5 & 0.7 & 0.6 \\
Fixed step 0.95 & 0.8 & 1.1 & 0.9 & 0.2 & 1.1 & 0.8 & 0.7 & 0.3 \\
Anderson & $-1.1$ & $-0.7$ & 0.7 & 0.3 & 0.8 & 1.0 & 1.3 & 0.5 \\
Broyden & 3.6 & 4.9 & 1.8 & 0.5 & 1.7 & $-0.4$ & 2.0 & 0.9 \\
\midrule
\leapband\leapname{} (std.) & 5.7 & 6.6 & 2.2 & 1.2 & 3.0 & \textbf{2.2} & \textbf{2.5} & \textbf{1.7} \\
\leapband\leapname{} (strict) & \textbf{6.8} & \textbf{6.9} & \textbf{2.7} & \textbf{2.1} & \textbf{3.8} & 1.3 & 2.4 & 1.0 \\
\midrule
Accuracy gap & \multicolumn{2}{c}{$+3.00$} & \multicolumn{2}{c}{$+0.25$} & \multicolumn{2}{c}{$-0.25$} & \multicolumn{2}{c}{$-1.25$} \\
\bottomrule
\end{tabular*}
\end{table}

\clearpage
\begin{table}[H]
\caption{\textbf{Recurrent 1B models on 5,078 math problems.} Bold marks the fewest layers per token and highest accuracy (\%) in each panel. The upper panel uses a common exit threshold. Paired runs below vary only the first corrected pass (\cref{app:pred-p1}).}
\label{tab:retro-main}
\centering
\small
\renewcommand{\arraystretch}{1.10}
\setlength{\tabcolsep}{1.1pt}
\begin{tabular*}{\linewidth}{@{\extracolsep{\fill}}lrrrrrr@{}}
\toprule
 & \multicolumn{2}{c}{Llama} & \multicolumn{2}{c}{TinyLlama} & \multicolumn{2}{c}{OLMo} \\
\cmidrule(lr){2-3}\cmidrule(lr){4-5}\cmidrule(l){6-7}
Method & Layers$\downarrow$ & Acc.$\uparrow$ & Layers$\downarrow$ & Acc.$\uparrow$ & Layers$\downarrow$ & Acc.$\uparrow$ \\
\midrule
Native & 34.36 & \textbf{73.71} & 44.85 & \textbf{67.66} & 36.40 & \textbf{74.22} \\
FlyingStart & 30.85 & 73.45 & 40.68 & 67.05 & 31.89 & 73.83 \\
\quad + TAPS (BB) & 30.41 & 73.32 & 39.78 & 67.09 & 31.19 & 74.12 \\
\leapband\quad + \leapname & \textbf{28.17} & 73.22 & \textbf{36.89} & 67.13 & \textbf{28.78} & 73.63 \\
\midrule
\multicolumn{7}{@{}l}{\emph{First corrected pass, paired runs}} \\
Passes 2--14 & 28.16 & 73.18 & 36.90 & \textbf{67.11} & 28.78 & \textbf{73.45} \\
\leapband Passes 1--14 & \textbf{26.86} & \textbf{73.20} & \textbf{34.89} & 67.07 & \textbf{27.36} & 73.02 \\
\bottomrule
\end{tabular*}
\end{table}

\section{Other models and tasks}\label{app:models}

\subsection{Retrofitted models}\label{app:transfer}

\noindent\textbf{Training depth.}
We use rank-256 maps with one refit on nine retrofits \citep{mcleish2025retrofit}. After FlyingStart, models trained with 32, 16 and 8 recurrences average 3.8--4.1, 3.3--3.5 and 3.0--3.1 passes. For eight recurrences, \ours{} saves less than one layer at equal agreement on held-out replay and costs 1.04 extra layers on TinyLlama at equal NLL.

\paragraph{First-pass correction.}\label{app:pred-p1}
Adding a pass-one correction to the maps for passes 2--14 saves another 0.75 layers on average across nine checkpoints at equal agreement. On Math, the paired changes in accuracy for Llama, TinyLlama and OLMo are $+0.02$ $[-0.55,0.57]$, $-0.04$ $[-0.61,0.55]$ and $-0.43$ $[-0.95,0.08]$ points.

\subsection{Predicting layers saved across models}\label{app:pred-e6}

Across Huginn and nine retrofits, we multiply the fraction of distance removed at pass two by the recurrent layers left after pass one under FlyingStart. This product correlates with layers saved at equal agreement ($\rho=0.98$). After subtracting training-depth group means within the retrofits, the rank correlations are 0.82 for remaining layers and $-0.12$ for distance removed.

\subsection{Cross-task transfer on Huginn}\label{app:tasks}

The methods share a warm start fitted on GSM8K. We fit rank-256 corrections on 256 further questions without answers. We use the 27-task BBH mean, strict prompt accuracy on IFEval and pass@1 on code \citep{suzgun2023bbh,zhou2023ifeval,chen2021humaneval,austin2021mbpp}. \ours{} saves 1.09 layers on HumanEval and 7.99 on Math over FlyingStart. TAPS scores higher on both code suites.

\par\vfill

\begin{figure}[H]
\centering
\includegraphics[width=\linewidth]{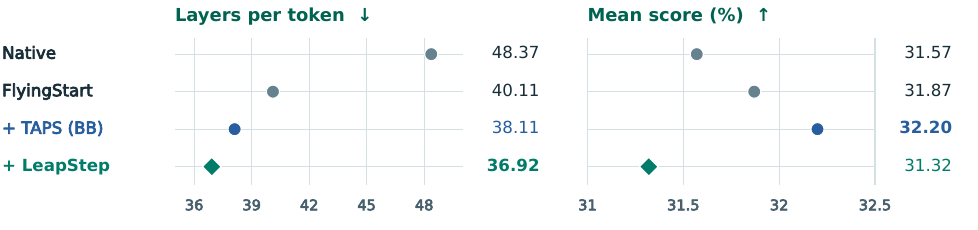}
\caption{\textbf{Cross-task transfer on Huginn.} Math, BBH, IFEval, HumanEval and MBPP receive equal weight. Warm starts use GSM8K only. We use $\varepsilon=0.085$, one refit for \ours{} and no Catch-up.}
\label{fig:app-transfer}
\end{figure}

\clearpage

\begingroup
\setlength{\intextsep}{3pt}
\begin{table}[H]
\caption{\textbf{LoopUS one-pass accuracy (\%) on 5,078 Math problems.} We fit three corrections to the same two-pass target on shared trajectories from 256 calibration questions. Residual is linear in $h_1-h_0$, State affine in $h_1$ and Pair affine in $[h_1,h_0]$. The last two columns give paired accuracy differences in points with 95\% intervals.}
\label{tab:loop-input}
\centering\small
\begin{tabular*}{\linewidth}{@{\extracolsep{\fill}}lrrrrcc@{}}
\toprule
Model & Layers & Residual & State & Pair & State $-$ Residual & Pair $-$ Residual \\
\midrule
1.7B & 28 & 80.05 & 79.95 & 79.74 & $-0.10\;[-0.59,+0.37]$ & $-0.32\;[-0.85,+0.18]$ \\
4B & 36 & 89.86 & 89.76 & 89.78 & $-0.10\;[-0.43,+0.26]$ & $-0.08\;[-0.43,+0.30]$ \\
\bottomrule
\end{tabular*}
\end{table}

\begin{table}[H]
\caption{\textbf{LoopUS timing.} One pass with \ours{} versus two passes on a shared A100 80GB PCIe GPU (40 requests per setting). Rates cover generation. End-to-end speedups include prefill.}
\label{tab:app-loopus-wall}
\centering
\small
\setlength{\tabcolsep}{4pt}
\begin{tabular}{lcccccccc}
\toprule
 & & \multicolumn{3}{c}{Batch 1 (ms/token)} & \multicolumn{3}{c}{Batch 16 (tokens/s)} & End to end \\
\cmidrule(lr){3-5}\cmidrule(lr){6-8}
Model & Layer ratio & two passes & \ours{} & Speedup & two passes & \ours{} & Speedup & batch 1 / 16 \\
\midrule
LoopUS-4B & $1.92\times$ & 90.2 & 52.1 & $\mathbf{1.73}\times$\ci{1.68}{1.78} & 67 & 119 & $\mathbf{1.76}\times$\ci{1.62}{1.92} & $1.68\times$ / $1.79\times$ \\
LoopUS-1.7B & $1.89\times$ & 83.0 & 49.3 & $\mathbf{1.68}\times$\ci{1.59}{1.78} & 86 & 146 & $\mathbf{1.69}\times$\ci{1.58}{1.79} & $1.64\times$ / $1.69\times$ \\
\bottomrule
\end{tabular}
\end{table}
\endgroup

\subsection{Models with fixed reference depth}\label{app:loopus}

\paragraph{Reference depth.} LoopUS \citep{park2026loopus} places a gated recurrent block (25 layers on 1.7B, 33 on 4B) between two input layers and one output layer. The gate mixes the block output with the previous state. Two passes minimize teacher-forced NLL on 20 development prompts and serve as our reference.

\paragraph{Replacing the second pass.}
We fit a full-rank ridge map from $h_1-h_0$ to $h_2-h_1$ on 30\% of positions from 128 GSM8K questions without solutions, selecting regularization on the last quarter. We apply $h_1'=h_1+C(h_1-h_0)$ once to each token during prefill and generation. We stop and score greedy decoding at the first complete answer sentence.
On Math, the paired accuracy differences from two passes are $-0.12$ points $[-0.57,0.33]$ on 1.7B and $-0.61$ $[-1.24,0.00]$ on 4B. Only 1.7B meets the prespecified criterion of a lower 95\% bound above $-1$ point.

\subsection{Ouro}\label{app:ouro}
 Ouro \citep{zhu2025ouro} repeats 24 or 48 layers four times. We run $k$ passes at every prompt and generation position. A rank-256 map fitted on 256 GSM8K questions predicts $X_4-X_k$ from $X_k-X_{k-1}$. We correct only the readout, leaving the cache at depth $k$.

\begin{figure}[H]
\centering
\includegraphics[width=\linewidth]{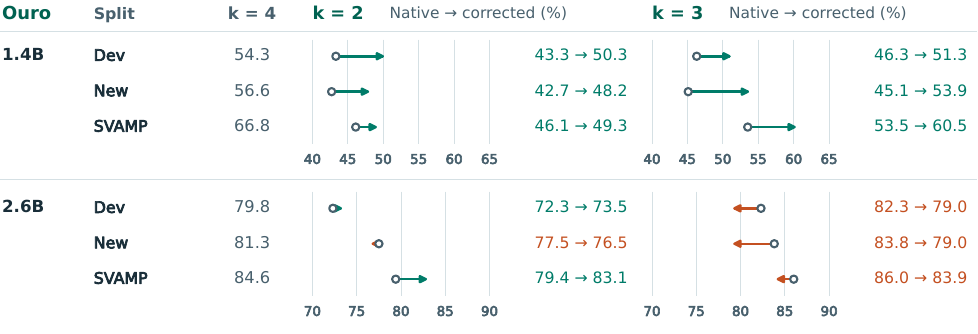}
\caption{\textbf{Ouro accuracy before and after readout correction.} Arrows compare the same depth before and after correction. We use greedy zero-shot chain-of-thought decoding on 400 development questions, 1,000 new GSM8K questions and 1,000 SVAMP problems. Differences have paired 95\% intervals.}
\label{fig:app-ouro}
\end{figure}

At pass three, the correction in \cref{fig:app-ouro} reduces the distance to the fourth state by 14\% on Ouro-1.4B and 12\% on Ouro-2.6B. On the 1,000 unused GSM8K questions, accuracy changes by $+8.8$ points $[5.6,12.0]$ and $-4.8$ points $[-7.0,-2.6]$, respectively. On the larger model, three unmodified passes already outperform four by 2.5 points $[0.1,4.9]$. On Ouro-1.4B, the native gate at threshold 0.3 averages 2.4 passes with 98.2\% agreement, above the 97.2\% of the corrected third pass.

\par\vfill

\begin{thebibliography}{42}
\providecommand{\natexlab}[1]{#1}
\providecommand{\url}[1]{\texttt{#1}}
\expandafter\ifx\csname urlstyle\endcsname\relax
  \providecommand{\doi}[1]{doi: #1}\else
  \providecommand{\doi}{doi: \begingroup \urlstyle{rm}\Url}\fi

\bibitem[Austin et~al.(2021)Austin, Odena, Nye, Bosma, Michalewski, Dohan,
  Jiang, Cai, Terry, Le, and Sutton]{austin2021mbpp}
Jacob Austin, Augustus Odena, Maxwell Nye, Maarten Bosma, Henryk Michalewski,
  David Dohan, Ellen Jiang, Carrie Cai, Michael Terry, Quoc Le, and Charles
  Sutton.
\newblock Program synthesis with large language models.
\newblock \emph{arXiv preprint arXiv:2108.07732}, 2021.

\bibitem[Bae et~al.(2023)Bae, Ko, Song, and Yun]{bae2023free}
Sangmin Bae, Jongwoo Ko, Hwanjun Song, and Se-Young Yun.
\newblock Fast and robust early-exiting framework for autoregressive language
  models with synchronized parallel decoding.
\newblock In \emph{Proceedings of the 2023 Conference on Empirical Methods in
  Natural Language Processing}, pages 5910--5924, 2023.
\newblock \doi{10.18653/v1/2023.emnlp-main.362}.

\bibitem[Bai et~al.(2019)Bai, Kolter, and Koltun]{bai2019deq}
Shaojie Bai, J.~Zico Kolter, and Vladlen Koltun.
\newblock Deep equilibrium models.
\newblock In \emph{Advances in Neural Information Processing Systems}, 2019.

\bibitem[Bai et~al.(2022)Bai, Koltun, and Kolter]{bai2022hyperdeq}
Shaojie Bai, Vladlen Koltun, and J.~Zico Kolter.
\newblock Neural deep equilibrium solvers.
\newblock In \emph{International Conference on Learning Representations}, 2022.

\bibitem[Broyden(1965)]{broyden1965}
Charles~G. Broyden.
\newblock A class of methods for solving nonlinear simultaneous equations.
\newblock \emph{Mathematics of Computation}, 19\penalty0 (92):\penalty0
  577--593, 1965.

\bibitem[Chen et~al.(2021)Chen, Tworek, Jun, Yuan, Pinto, Kaplan, Edwards,
  Burda, Joseph, Brockman, et~al.]{chen2021humaneval}
Mark Chen, Jerry Tworek, Heewoo Jun, Qiming Yuan, Henrique Ponde de~Oliveira
  Pinto, Jared Kaplan, Harri Edwards, Yuri Burda, Nicholas Joseph, Greg
  Brockman, et~al.
\newblock Evaluating large language models trained on code.
\newblock \emph{arXiv preprint arXiv:2107.03374}, 2021.

\bibitem[Chen et~al.(2018)Chen, Liu, Wang, and Yin]{chen2018lista}
Xiaohan Chen, Jialin Liu, Zhangyang Wang, and Wotao Yin.
\newblock Theoretical linear convergence of unfolded {ISTA} and its practical
  weights and thresholds.
\newblock \emph{Advances in Neural Information Processing Systems}, 2018.

\bibitem[Cobbe et~al.(2021)Cobbe, Kosaraju, Bavarian, et~al.]{cobbe2021gsm8k}
Karl Cobbe, Vineet Kosaraju, Mohammad Bavarian, et~al.
\newblock Training verifiers to solve math word problems.
\newblock \emph{arXiv preprint arXiv:2110.14168}, 2021.

\bibitem[Dehghani et~al.(2019)Dehghani, Gouws, Vinyals, Uszkoreit, and
  Kaiser]{dehghani2019ut}
Mostafa Dehghani, Stephan Gouws, Oriol Vinyals, Jakob Uszkoreit, and {\L}ukasz
  Kaiser.
\newblock Universal transformers.
\newblock In \emph{International Conference on Learning Representations}, 2019.

\bibitem[Elhoushi et~al.(2024)Elhoushi, Shrivastava, Liskovich, Hosmer, Wasti,
  Lai, Mahmoud, Acun, Agarwal, Roman, Aly, Chen, and Wu]{elhoushi2024layerskip}
Mostafa Elhoushi, Akshat Shrivastava, Diana Liskovich, Basil Hosmer, Bram
  Wasti, Liangzhen Lai, Anas Mahmoud, Bilge Acun, Saurabh Agarwal, Ahmed Roman,
  Ahmed Aly, Beidi Chen, and Carole-Jean Wu.
\newblock {LayerSkip}: Enabling early exit inference and self-speculative
  decoding.
\newblock In \emph{Proceedings of the 62nd Annual Meeting of the Association
  for Computational Linguistics (Volume 1: Long Papers)}, pages 12622--12642.
  Association for Computational Linguistics, 2024.
\newblock \doi{10.18653/v1/2024.acl-long.681}.

\bibitem[Geiping et~al.(2025)Geiping, McLeish, Jain, Kirchenbauer, Singh,
  Bartoldson, Kailkhura, Bhatele, and Goldstein]{geiping2025huginn}
Jonas Geiping, Sean McLeish, Neel Jain, John Kirchenbauer, Siddharth Singh,
  Brian~R. Bartoldson, Bhavya Kailkhura, Abhinav Bhatele, and Tom Goldstein.
\newblock Scaling up test-time compute with latent reasoning: A recurrent depth
  approach.
\newblock \emph{arXiv preprint arXiv:2502.05171}, 2025.

\bibitem[Gong and Wang(2026)]{gong2026loopbehind}
Xijie Gong and Tonghan Wang.
\newblock Loop behind: Rethinking where extra loops pay off in looped language
  models.
\newblock \emph{Preprints.org, 202612.0250}, 2026.

\bibitem[Gregor and LeCun(2010)]{gregor2010lista}
Karol Gregor and Yann LeCun.
\newblock Learning fast approximations of sparse coding.
\newblock In \emph{International Conference on Machine Learning}, 2010.

\bibitem[Guo et~al.(2026)Guo, Wu, Du, Huo, Shao, Vasilakos, and
  Wen]{guo2026rightdirection}
Zhihao Guo, Zonghan Wu, Haizhou Du, Huan Huo, Yilei Shao, Athanasios~V.
  Vasilakos, and Qingsong Wen.
\newblock Right direction, wrong step: Geometric analysis of finite-step
  failure in looped transformers.
\newblock \emph{arXiv preprint arXiv:2609.16665}, 2026.

\bibitem[Jeddi et~al.(2026)Jeddi, Ciccone, and Taati]{jeddi2026loopformer}
Ahmadreza Jeddi, Marco Ciccone, and Babak Taati.
\newblock {LoopFormer}: Elastic-depth looped transformers for latent reasoning
  via shortcut modulation.
\newblock \emph{arXiv preprint arXiv:2602.11451}, 2026.

\bibitem[Kuo et~al.(2026)Kuo, Chayti, Reizinger, Brendel, and
  Jaggi]{kuo2026stopping}
Hsun-Yu Kuo, El~Mahdi Chayti, Patrik Reizinger, Wieland Brendel, and Martin
  Jaggi.
\newblock Stabilizing extrapolation in looped transformers via learned
  stochastic stopping.
\newblock \emph{arXiv preprint arXiv:2606.29983}, 2026.

\bibitem[Leviathan et~al.(2023)Leviathan, Kalman, and
  Matias]{leviathan2023speculative}
Yaniv Leviathan, Matan Kalman, and Yossi Matias.
\newblock Fast inference from transformers via speculative decoding.
\newblock In \emph{Proceedings of the 40th International Conference on Machine
  Learning}, volume 202 of \emph{Proceedings of Machine Learning Research},
  pages 19274--19286. PMLR, 2023.

\bibitem[Li et~al.(2026)Li, Lu, and Ni]{li2026flyingstart}
Runguo Li, Dezhen Lu, and Zixiang Ni.
\newblock Flyingstart: Learned cross-token warm starts for fixed-point decoding
  in recurrent-depth language models.
\newblock \emph{arXiv preprint arXiv:2611.34492}, 2026.

\bibitem[Li et~al.(2024)Li, Wei, Zhang, and Zhang]{li2024eagle}
Yuhui Li, Fangyun Wei, Chao Zhang, and Hongyang Zhang.
\newblock {EAGLE}: Speculative sampling requires rethinking feature
  uncertainty.
\newblock In \emph{Proceedings of the 41st International Conference on Machine
  Learning}, volume 235 of \emph{Proceedings of Machine Learning Research},
  pages 28935--28948. PMLR, 2024.

\bibitem[Lin et~al.(2026)Lin, Ling, Xu, and Qiu]{lin2026cdeq}
Junchao Lin, Zenan Ling, Jingwen Xu, and Robert~C. Qiu.
\newblock Consistency deep equilibrium models.
\newblock In \emph{International Conference on Machine Learning}, pages
  74652--74669, 2026.

\bibitem[Liu et~al.(2019)Liu, Chen, Wang, and Yin]{liu2019alista}
Jialin Liu, Xiaohan Chen, Zhangyang Wang, and Wotao Yin.
\newblock {ALISTA}: Analytic weights are as good as learned weights in {LISTA}.
\newblock In \emph{International Conference on Learning Representations}, 2019.

\bibitem[Liu et~al.(2026{\natexlab{a}})Liu, Guo, Wang, Wang, and
  Wang]{liu2026rld}
Jizhihui Liu, Mingyue Guo, Jinpeng Wang, Lu~Wang, and Yaowei Wang.
\newblock Rectifying latent dynamics inside looped transformers.
\newblock \emph{arXiv preprint arXiv:2611.37814}, 2026{\natexlab{a}}.

\bibitem[Liu et~al.(2026{\natexlab{b}})Liu, Zheng, Chen, Dilip, Bai, Jiao,
  Wang, and Zhang]{liu2026loopcd}
Weihao Liu, Huangjie Zheng, Tianrong Chen, Rohit Dilip, Richard~He Bai, Yizhu
  Jiao, Yuyang Wang, and Ruixiang Zhang.
\newblock Decoding looped transformers better for (almost) free.
\newblock \emph{arXiv preprint arXiv:2610.02185}, 2026{\natexlab{b}}.

\bibitem[McLeish et~al.(2025)McLeish, Li, Kirchenbauer, Kalra, Bartoldson,
  Kailkhura, Schwarzschild, Geiping, Goldstein, and
  Goldblum]{mcleish2025retrofit}
Sean McLeish, Ang Li, John Kirchenbauer, Dayal~Singh Kalra, Brian~R.
  Bartoldson, Bhavya Kailkhura, Avi Schwarzschild, Jonas Geiping, Tom
  Goldstein, and Micah Goldblum.
\newblock Teaching pretrained language models to think deeper with retrofitted
  recurrence.
\newblock \emph{arXiv preprint arXiv:2511.07384}, 2025.

\bibitem[Miao et~al.(2020)Miao, Liang, and Su]{miao2020asdiv}
Shen-yun Miao, Chao-Chun Liang, and Keh-Yih Su.
\newblock A diverse corpus for evaluating and developing {E}nglish math word
  problem solvers.
\newblock In \emph{Proceedings of the 58th Annual Meeting of the Association
  for Computational Linguistics}, pages 975--984, 2020.

\bibitem[Movahedi et~al.(2026)Movahedi, Milovanovi{\'c}, Feigin, Theus,
  Hofmann, Boeva, Rusch, and Orvieto]{movahedi2026fprm}
Sajad Movahedi, Vera Milovanovi{\'c}, Shlomo~Libo Feigin, Alexander Theus,
  Thomas Hofmann, Valentina Boeva, T.~Konstantin Rusch, and Antonio Orvieto.
\newblock Fixed-point reasoners: Stable and adaptive deep looped transformers.
\newblock \emph{arXiv preprint arXiv:2606.18206}, 2026.

\bibitem[Park et~al.(2026)Park, Lee, Kim, and Bae]{park2026loopus}
Taekhyun Park, Yongjae Lee, Dohee Kim, and Hyerim Bae.
\newblock Loopus: Recasting pretrained llms into looped latent refinement
  models.
\newblock \emph{arXiv preprint arXiv:2605.11011}, 2026.

\bibitem[Patel et~al.(2021)Patel, Bhattamishra, and Goyal]{patel2021svamp}
Arkil Patel, Satwik Bhattamishra, and Navin Goyal.
\newblock Are {NLP} models really able to solve simple math word problems?
\newblock In \emph{Proceedings of the 2021 Conference of the North American
  Chapter of the Association for Computational Linguistics}, pages 2080--2094,
  2021.

\bibitem[Ross et~al.(2011)Ross, Gordon, and Bagnell]{ross2011dagger}
St{\'e}phane Ross, Geoffrey~J. Gordon, and J.~Andrew Bagnell.
\newblock A reduction of imitation learning and structured prediction to
  no-regret online learning.
\newblock In \emph{Proceedings of the Fourteenth International Conference on
  Artificial Intelligence and Statistics}, pages 627--635, 2011.

\bibitem[Roy and Roth(2015)]{roy2015multiarith}
Subhro Roy and Dan Roth.
\newblock Solving general arithmetic word problems.
\newblock In \emph{Proceedings of the 2015 Conference on Empirical Methods in
  Natural Language Processing}, pages 1743--1752, 2015.

\bibitem[Schuster et~al.(2022)Schuster, Fisch, Gupta, Dehghani, Bahri, Tran,
  Tay, and Metzler]{schuster2022confident}
Tal Schuster, Adam Fisch, Jai Gupta, Mostafa Dehghani, Dara Bahri, Vinh~Q.
  Tran, Yi~Tay, and Donald Metzler.
\newblock Confident adaptive language modeling.
\newblock In \emph{Advances in Neural Information Processing Systems}, 2022.

\bibitem[Suzgun et~al.(2023)Suzgun, Scales, Sch{\"a}rli, Gehrmann, Tay, Chung,
  Chowdhery, Le, Chi, Zhou, and Wei]{suzgun2023bbh}
Mirac Suzgun, Nathan Scales, Nathanael Sch{\"a}rli, Sebastian Gehrmann, Yi~Tay,
  Hyung~Won Chung, Aakanksha Chowdhery, Quoc~V. Le, Ed~H. Chi, Denny Zhou, and
  Jason Wei.
\newblock Challenging {BIG}-bench tasks and whether chain-of-thought can solve
  them.
\newblock In \emph{Findings of the Association for Computational Linguistics:
  ACL 2023}, pages 13003--13051, 2023.

\bibitem[Tang et~al.(2024)Tang, Zhu, Li, Appalaraju, Mahadevan, and
  Manmatha]{tang2024deed}
Peng Tang, Pengkai Zhu, Tian Li, Srikar Appalaraju, Vijay Mahadevan, and
  R.~Manmatha.
\newblock {DEED}: Dynamic early exit on decoder for accelerating
  encoder-decoder transformer models.
\newblock In \emph{Findings of the Association for Computational Linguistics:
  {NAACL} 2024}, pages 116--131, 2024.
\newblock \doi{10.18653/v1/2024.findings-naacl.9}.

\bibitem[Walker and Ni(2011)]{walker2011anderson}
Homer~F. Walker and Peng Ni.
\newblock Anderson acceleration for fixed-point iterations.
\newblock \emph{SIAM Journal on Numerical Analysis}, 49\penalty0 (4):\penalty0
  1715--1735, 2011.

\bibitem[Wang et~al.(2026)Wang, Yu, Ren, Wei, Jing, and Tao]{taps2026}
Boyuan Wang, Chengyao Yu, Jiaxi Ren, Hongxin Wei, Bingyi Jing, and Yuxin Tao.
\newblock Scheduling recursive reasoning in looped transformers.
\newblock \emph{arXiv preprint arXiv:2609.36653}, 2026.

\bibitem[Xiong and De~la Torre(2013)]{xiong2013sdm}
Xuehan Xiong and Fernando De~la Torre.
\newblock Supervised descent method and its applications to face alignment.
\newblock In \emph{IEEE Conference on Computer Vision and Pattern Recognition},
  2013.

\bibitem[Yang et~al.(2026)Yang, Han, Zhang, Wei, Shao, Guo, and Li]{stars2026}
Xiao-Wen Yang, Ziyu Han, Xi-Hua Zhang, Wen-Da Wei, Jie-Jing Shao, Lan-Zhe Guo,
  and Yu-Feng Li.
\newblock Stabilizing recurrent dynamics for test-time scalable latent
  reasoning in looped language models.
\newblock \emph{arXiv preprint arXiv:2605.26733}, 2026.

\bibitem[{Yom Din} et~al.(2023){Yom Din}, Karidi, Choshen, and
  Geva]{yomdin2023jump}
Alexander {Yom Din}, Taelin Karidi, Leshem Choshen, and Mor Geva.
\newblock Jump to conclusions: Short-cutting transformers with linear
  transformations.
\newblock \emph{arXiv preprint arXiv:2303.09435}, 2023.

\bibitem[Yu et~al.(2026)Yu, Long, and Song]{yu2026olt}
Zijie Yu, Teng Long, and Yue Song.
\newblock Orthogonal looped transformer.
\newblock \emph{arXiv preprint arXiv:2612.24410}, 2026.

\bibitem[Zhao and Tang(2026)]{zhao2026oneloop}
Yifei Zhao and Ying Tang.
\newblock Towards one-loop inference for looped language models.
\newblock \emph{arXiv preprint arXiv:2611.37142}, 2026.

\bibitem[Zhou et~al.(2023)Zhou, Lu, Mishra, Brahma, Basu, Luan, Zhou, and
  Hou]{zhou2023ifeval}
Jeffrey Zhou, Tianjian Lu, Swaroop Mishra, Siddhartha Brahma, Sujoy Basu,
  Yi~Luan, Denny Zhou, and Le~Hou.
\newblock Instruction-following evaluation for large language models.
\newblock \emph{arXiv preprint arXiv:2311.07911}, 2023.

\bibitem[Zhu et~al.(2025)]{zhu2025ouro}
Rui-Jie Zhu et~al.
\newblock Scaling latent reasoning via looped language models.
\newblock \emph{arXiv preprint arXiv:2510.25741}, 2025.

\end{thebibliography}
\end{document}